%% file: arxiv_preprint.tex
\pdfoutput=1
\documentclass[10pt]{article}

\newif\ifworkshop
\workshopfalse
\newif\ifarxiv
\arxivtrue

\input{macros}

\begin{document}
\makepapertitle

\input{sections/abstract}
\input{sections/introduction}
\input{sections/background}
\input{sections/theory_method}
\input{sections/experiments}
\input{sections/discussion_ethics}

\bibliographystyle{plainnat}
\bibliography{references}

\clearpage
\input{sections/appendix_proofs}
\end{document}

%% file: macros.tex
\usepackage[utf8]{inputenc}
\usepackage[T1]{fontenc}
\usepackage{lmodern}
\usepackage{microtype}
\usepackage{amsmath,amssymb,amsthm,mathtools}
\usepackage{booktabs}
\usepackage{multirow}
\usepackage{graphicx}
\usepackage{xcolor}
\usepackage{algorithm}
\usepackage{algpseudocode}
\usepackage{enumitem}
\usepackage{subcaption}
\usepackage[numbers,sort&compress]{natbib}
\usepackage{xurl}
\usepackage[colorlinks=true,linkcolor=blue!60!black,citecolor=blue!60!black,urlcolor=blue!60!black]{hyperref}

\usepackage{titlesec}
\ifworkshop
  \usepackage[letterpaper,margin=0.47in,columnsep=0.18in]{geometry}
  \titlespacing*{\section}{0pt}{3pt plus 1pt minus 1pt}{1pt plus 0.5pt}
  \titlespacing*{\subsection}{0pt}{2.5pt plus 1pt minus 1pt}{0.8pt plus 0.5pt}
  \titlespacing*{\paragraph}{0pt}{1.5pt plus 0.5pt}{0.35em}
  \AtBeginDocument{\setlength{\abovedisplayskip}{3.5pt plus 1pt minus 1pt}\setlength{\belowdisplayskip}{3.5pt plus 1pt minus 1pt}}
\else
  \usepackage[letterpaper,margin=0.88in]{geometry}
  \usepackage{placeins}
  \titlespacing*{\section}{0pt}{11pt plus 3pt minus 2pt}{5pt plus 1pt}
  \titlespacing*{\subsection}{0pt}{8pt plus 2pt minus 1pt}{3pt plus 1pt}
  \titlespacing*{\paragraph}{0pt}{5pt plus 1pt}{0.6em}
\fi

\theoremstyle{plain}
\newtheorem{theorem}{Theorem}
\newtheorem{proposition}{Proposition}

\theoremstyle{definition}

\theoremstyle{remark}
\newtheorem{remark}{Remark}

\newcommand{\E}{\mathbb{E}}
\newcommand{\Prob}{\mathbb{P}}
\newcommand{\R}{\mathbb{R}}

\newcommand{\Vocab}{\mathcal{V}}
\newcommand{\ExpDist}{\mathrm{Exp}}
\newcommand{\GammaDist}{\mathrm{Gamma}}
\newcommand{\Unif}{\mathrm{Unif}}

\newcommand{\MI}{\mathrm{MI}}
\newcommand{\textgrain}{\texttt{textGrain}}
\newcommand{\cwec}{CWEC}
\newcommand{\sira}{SIRA}
\newcommand{\surptopk}{Surprisal-TopK}
\newcommand{\enttopk}{Entropy-TopK}
\newcommand{\blake}{BLAKE3}

\makeatletter
\@ifundefined{ifarxiv}{\newif\ifarxiv\arxivfalse}{}
\makeatother

\ifworkshop
  \newcommand{\maybeResizeTable}[1]{#1}
\else
  \newcommand{\maybeResizeTable}[1]{#1}
\fi

\ifworkshop
\newcommand{\makepapertitle}{%
  \twocolumn[{%
    \begin{center}
      \rule{\linewidth}{1.4pt}\\[0.35em]
      {\Large\bfseries Entropy-Weighted Window Coverage for Auditing Language Model Watermarks\par}
      \vspace{0.25em}
      \rule{\linewidth}{0.6pt}\\[0.4em]
      {\normalsize\bfseries Anonymous Authors}\quad{\small(Double-Blind Workshop Submission)}
    \end{center}
    \vspace{0.25em}
  }]%
}
\else
\newcommand{\makepapertitle}{%
  \begin{center}
    \rule{\linewidth}{1.6pt}\\[0.55em]
    {\LARGE\bfseries Entropy-Weighted Window Coverage for Auditing\\Language Model Watermarks\par}
    \vspace{0.45em}
    \rule{\linewidth}{0.7pt}\\[0.7em]
    \ifarxiv
      {\large\bfseries Jun Yang}\\[0.25em]
      {\normalsize University of Helsinki}\\[0.15em]
      {\small\texttt{jun.yang@helsinki.fi}}
    \else
      {\large\bfseries Anonymous Authors}\\[0.2em]
      {\small Double-Blind Conference Submission}
    \fi
  \end{center}
  \vspace{0.35em}
}
\fi

%% file: sections/abstract.tex
\begin{abstract}
A sliding-window watermark hashes a secret key with the preceding $L$ tokens to score candidate next tokens: the generator favors high scores, and the detector flags passages whose score alignment yields a $p$-value below $\alpha$.
Entropy-calibrated schemes such as OpenAI's \textgrain{} scale their watermark target with next-token uncertainty (entropy) while preserving the key-averaged distribution.
Black-box robustness auditing asks whether replacing a bounded budget of words, without the generator, its tokenizer, the key, or detector queries, leaves a passage undetected ($p \ge \alpha$) while seeking to preserve meaning.
Existing selectors include methods ranking words by token surprisal (the negative log-probability of the sampled token, which can be large even when entropy is small) and methods counting affected windows equally.

We introduce Cascaded Window-Entropy Cover (\cwec{}).
Because replacing one token can alter keyed lookups across up to $L+1$ positions, \cwec{} uses a small cross-family proxy model to estimate entropy and surprisal, greedily selects words maximizing newly covered proxy entropy minus a first-token surprisal penalty (discouraging edits to rare content words), and replaces them via an infilling model.

Across $450$ \textgrain{} passages from three model families, a $20\%$ word-selection budget leaves $75.1\%$ undetected at $\alpha=0.01$ with \cwec{}, versus $39.3\%$ for random selection, $52.4\%$ for surprisal-based selection, and $63.3\%$ for unweighted window coverage at similar context-pair survival.
Greedy \cwec{} closely matches the exact proxy optimum, retains higher embedding similarity than per-word entropy and surprisal baselines and unweighted coverage (while raising perplexity), and beats per-word baselines on green-list KGW and Gumbel-max watermarks on Mistral-7B.
\end{abstract}

%% file: sections/introduction.tex
\section{Introduction}
\label{sec:intro}

\ifworkshop
\else
A statistical watermarking scheme pairs a language model generator with a detector sharing a secret key to support provenance verification, including machine-readable marking obligations such as Article~50(2) of the European Union AI Act~\citep{euaiact2024}.
At each decoding step, a sliding-window generator hashes the secret key with the preceding $L$-token context window to assign pseudorandom scores to candidate next tokens and nudges sampling toward higher-scoring choices; the watermark is the resulting statistical alignment between the passage's tokens and those keyed scores, which the paired detector tests on a candidate text by computing a $p$-value.
Early schemes biased token logits toward pseudorandom ``green lists'' (the Kirchenbauer--Geiping--Wen, or KGW, watermark~\citep{kirchenbauer2023watermark}), altering the next-token distribution.
Later marginal-preserving methods alter per-key sampling probabilities while averaging back to the original next-token distribution across keys, using Gumbel-max sampling~\citep{aaronson2023watermarking,kuditipudi2024robust}, unbiased reweighting~\citep{hu2024unbiased}, tournament sampling~\citep{dathathri2024synthid}, and dual-key localized schemes~\citep{sander2026textseal,sander2026textseal2}.
Building on this line, OpenAI's \textgrain{}~\citep{li2026textgrain,openai2026reference} scales its watermark target with next-token uncertainty (entropy): at each decoding step whose preceding $L$-token context has not appeared earlier (an \emph{eligible} step, $L=3$ by default), it hashes that context with the secret key to target a mutual-information fraction $\beta$ ($\beta=0.36$ by default, subject to upper bounds formalized in Section~\ref{sec:background}) of next-token entropy while preserving the key-averaged next-token distribution.

Evaluating how well watermarks survive bounded word edits is essential before relying on detectors for provenance verification: full paraphrasing rewrites most words and alters style, whereas bounded edits test whether detection persists under minimal perturbation.
In our benchmark on OpenAI's released \textgrain{} reference implementation (\texttt{textgrain.py}), a $20\%$ random word-selection budget leaves $39.3\%$ of passages undetected at significance level $\alpha=0.01$.
We ask whether choosing which words to replace increases evasion under the same \emph{word-selection budget} (selecting words for contextual replacements intended to preserve meaning) without access to the \emph{target model} (the language model that generated the passage), its tokenizer, the secret key, or detector queries, so that the paired detector no longer flags the passage ($p \ge \alpha$).
Existing black-box methods for this task include selectors based on token surprisal~\citep{cheng2025sira} or greedy interval coverage with fixed lexical weights~\citep{qingyi2026atw} (reviewed in Section~\ref{sec:related}).
Two properties of entropy-calibrated watermarks motivate combining next-token entropy estimates with overlap-aware coverage:
\begin{enumerate}[leftmargin=*,itemsep=1pt,topsep=2pt]
  \item \textbf{Next-token entropy versus token surprisal.} At any decoding step, \emph{next-token entropy} measures uncertainty before sampling (the expected negative log-probability under the target model's next-token distribution), whereas \emph{token surprisal} measures how unexpected the single sampled token was (its negative log-probability). Because \textgrain{} scales its mutual-information target with next-token entropy, an auditor aims to identify uncertain positions. For a fixed prefix, averaging over the secret key leaves the marginal distribution of token surprisal unchanged under \textgrain{} with mean equal to next-token entropy. As a single random draw, however, token surprisal can order positions differently from next-token entropy (for instance, a rare token inside a concentrated distribution has high surprisal despite small next-token entropy), motivating direct estimation of next-token entropy.
  \item \textbf{Unequal entropy across overlapping coverage windows.} Because \textgrain{} hashes the preceding $L$-token context window, replacing one target token without shifting surrounding token boundaries can change its own score lookup and up to $L$ subsequent $L$-token context hashes, forming a direct \emph{coverage window} of up to $L+1$ positions (up to $4$ tokens when $L=3$), while first-occurrence context deduplication can separately alter which repeated contexts are scored farther downstream. Positions within a coverage window can have different next-token entropies and therefore different mutual-information targets under \textgrain{}. Methods that score each word independently can select adjacent words with overlapping coverage windows, static window scores do not subtract already-covered positions, and unweighted window coverage assigns equal weight to low-entropy and high-entropy positions.
\end{enumerate}

Based on these two properties, we introduce \textbf{Cascaded Window-Entropy Cover (\cwec{})}, which selects words according to the newly covered next-token entropy in their coverage windows.
\cwec{} requires only the passage and the public context length $L$, without querying the target model, tokenizer, secret key, or detector.
Because the auditor lacks access to the target model, \cwec{} uses a small cross-family \emph{proxy model} to estimate next-token entropy (proxy entropy) and token surprisal (proxy surprisal) at each proxy token position.
Under a fixed word-selection budget, \cwec{} formulates word selection as maximum weighted coverage over $(L+1)$-token coverage windows minus a weighted penalty on each candidate word's first-token proxy surprisal to discourage editing rare content words, greedily selecting words that maximize uncovered proxy entropy minus this penalty; an \emph{infilling model} then supplies contextual replacements.
When the surprisal penalty is set to zero, the proxy coverage objective exhibits diminishing returns (monotone submodularity), guaranteeing that greedy selection covers at least $1-1/e$ of optimal proxy-entropy coverage.
\fi

\paragraph{Contributions.}
\ifworkshop
(1)~We prove marginal invariance of token surprisal (Prop.~\ref{prop:surprisal}), establish a $(1-1/e)$ greedy guarantee for unpenalized proxy coverage alongside exact interval dynamic programming (DP; Thm.~\ref{thm:submodular}), and relate covered target entropy to expected score reduction under fixed eligibility and score--entropy bounds (Prop.~\ref{prop:gamma}).
(2)~Across $450$ \textgrain{} passages from three target families ($450$ controls; cross-family auxiliary models), \cwec{} at a $20\%$ budget leaves $75.1\%$ undetected at $\alpha=0.01$ ($72.4\%$ on $406$ initially detected) vs.\ $39.3\%$ random and $52.4\%$ surprisal baselines~\citep{cheng2025sira}, retains higher embedding similarity than per-word entropy and surprisal baselines and unweighted coverage while raising perplexity, and beats per-word baselines on KGW and Gumbel-max (Mistral-7B).
(3)~Unpenalized \cwec{} beats unweighted coverage ($75.6\%$ vs.\ $63.3\%$) at similar eligible-context survival, outperforms spacing/static controls, and tracks exact interval DP.
\else
\begin{itemize}[leftmargin=*,itemsep=2pt,topsep=3pt]
  \item \textbf{Analysis (Section~\ref{sec:theory}):} We prove that marginal-preserving watermarks leave the marginal distribution of token surprisal unchanged while showing that observed token surprisal need not order positions by next-token entropy (Proposition~\ref{prop:surprisal}). We establish monotone submodularity and a $(1-1/e)$ greedy approximation guarantee for unpenalized proxy-entropy coverage over fixed coverage windows, relate it to exact one-dimensional (1D) interval dynamic programming (DP)~\citep{cohen2019interval} (which also solves the penalized proxy objective for a fixed number of selected words), and separate proxy-token coverage from target-token disruption (Theorem~\ref{thm:submodular}). We also derive a conditional model connecting the fraction of covered target entropy to expected detector-score reduction under fixed eligibility and explicit score--entropy bounds (Proposition~\ref{prop:gamma}).
  \item \textbf{Method (Section~\ref{sec:theory}, Algorithm~\ref{alg:cwec}):} Combining greedy marginal proxy-entropy updates across coverage windows of at most $L+1$ proxy tokens with a first-token proxy-surprisal penalty and contextual replacement via an infilling model, \cwec{} operates without target model weights, tokenizer, secret key, or detector queries.
  \item \textbf{Multi-model and cross-watermark evaluation (Section~\ref{sec:experiments}):} We audit OpenAI's official \textgrain{} reference implementation across $150$ prompts in three domains and three target model families ($450$ watermarked passages and $450$ unwatermarked controls, with cross-family proxy and infilling models), and evaluate transfer to KGW and Gumbel-max on Mistral-7B ($90$ passages per scheme). At a $20\%$ word-selection budget and matched word edit distances, \cwec{} achieves substantially higher evasion than random ($39.3\%$), per-word entropy ($48.9\%$), and surprisal-based baselines ($52.4\%$) across all three target model families ($75.1\%$ overall and $72.4\%$ on $406$ initially detected passages at $\alpha=0.01$) and outperforms the per-word entropy and surprisal baselines across all three watermarking schemes on Mistral-7B, while retaining higher passage embedding similarity than per-word entropy and surprisal selectors and unweighted window coverage alongside an increase in causal-LM perplexity.
  \item \textbf{Isolation of entropy weighting (Sections~\ref{sec:experiments} and~\ref{sec:discussion}):} Comparing \cwec{} against five window-coverage and spacing baselines as well as unpenalized and exact-DP variants of \cwec{} on the same $450$ \textgrain{} passages shows that when neither method uses a surprisal penalty, entropy-weighted coverage raises evasion from $63.3\%$ (unweighted coverage~\citep{qingyi2026atw}) to $75.6\%$ ($p=2.86\times 10^{-7}$) while nearly the same fraction of previously scored context-token pairs survives editing ($42.1\%$ and $42.2\%$); adding \cwec{}'s default surprisal penalty (weight $\lambda=0.15$) yields $75.1\%$ evasion and raises mean passage embedding similarity from $0.9610$ to $0.9644$. Greedy \cwec{} also outperforms regular spacing~\citep{zhou2026synthid} and static window-entropy scoring~\citep{nullmark2026skd}, while closely matching exact 1D interval DP~\citep{cohen2019interval} on the same proxy objective.
\end{itemize}
\fi

%% file: sections/background.tex
\ifworkshop
\section{Background: The \textgrain{} Watermark and Threat Model}
\label{sec:background}
\else
\section{Related Work}
\label{sec:related}

\paragraph{Context-dependent watermark robustness.}
One line of work characterizes how local edits propagate through sliding-window context hashes.
\citet{kirchenbauer2023watermark} first noted that editing a single token alters the hash context of subsequent tokens, and \citet{zhao2024provable} derived context-length-dependent edit-distance bounds for watermark survival.
Subsequent attack studies exploited successor-aware spacing for $L=1$ using queries to the target model~\citep{wu2024bypassing}, and analyzed the $(L+1)$-token disruption range and retokenization effects of character-level perturbations~\citep{zhang2026character}.
Unlike \citet{wu2024bypassing} and \citet{zhang2026character}, which rely on target-model queries or character-level noise rather than budgeted word replacement, \cwec{} performs query-free word selection weighted by proxy next-token entropy under an unknown target tokenizer.

\paragraph{Targeted rewriting and watermark removal.}
Watermark removal methods aim to dilute or erase the watermark signal while seeking to preserve meaning, and differ sharply in the access they assume.
Beyond unconstrained neural paraphrasing~\citep{krishna2023paraphrasing}, random-walk impossibility analyses~\citep{zhang2024sand}, and capability-aware evaluation suites~\citep{li2026marksec}, many targeted methods rely on target-model queries, detector feedback, or privileged access: watermark stealing~\citep{jovanovic2024stealing}, multi-key and detector-API exploits~\citep{pang2024nofree,milis2026public}, confidence smoothing~\citep{chang2025smoothing}, and adaptive evolutionary attacks~\citep{zhao2026markfades}, whereas reinforcement-learning methods such as RLCracker~\citep{huang2026rlcracker} train an editor from watermarked examples without detector queries.
In the stricter query-free single-passage setting, prior methods use token surprisal, including Self-Information Rewrite Attacks (\sira{})~\citep{cheng2025sira} (ranking positions by surprisal for masked reconstruction) and bias inversion~\citep{hwang2026inversion} (identifying a surprisal-based proxy suppression set for negative logit bias during rewriting), or per-token next-token entropy, as in entropy-guided word mutation~\citep{harelcanada2025sandcastles} and green-list entropy substitution~\citep{cai2026understanding}.
Because per-word selectors score positions individually, they can spend their word-selection budget on neighboring words with overlapping coverage windows rather than maximizing uncovered next-token entropy.

\paragraph{Budgeted evidence and interval coverage.}
A closer family of methods selects a bounded set of edits to disrupt context-dependent watermark evidence across multiple positions.
\citet{liu2026budgeted} optimizes the removal of KGW token-pair evidence using dynamic programming with a pinned target tokenizer and verified token-edit costs.
NullMark~\citep{nullmark2026skd} ranks localized candidate edits using multiple features including entropy and downstream token-history changes while enforcing non-overlap; in our ablation we implement a simplified static window-entropy control inspired by it.
Contemporaneous software repositories select edits within token windows~\citep{zhou2026synthid} (inspiring our regular strided-spacing control) or apply greedy interval coverage combining uncovered-window counts with fixed lexical weights~\citep{qingyi2026atw} (motivating our unweighted Uniform-Cover adaptation, which assigns equal weight to every proxy position to isolate entropy weighting), while classical interval-covering theory~\citep{cohen2019interval} provides exact polynomial-time dynamic programming for weighted one-dimensional (1D) interval coverage under a fixed selection budget.
In contrast, \cwec{} operates under an unknown target tokenizer by assigning each proxy token its estimated next-token entropy, recomputing uncovered entropy across $(L+1)$-token coverage windows after each word selection, and penalizing the proxy surprisal of each candidate word's first proxy token.

\paragraph{Entropy-calibrated watermarking and \textgrain{} audits.}
OpenAI introduced \textgrain{} in October 2026 and released an official reference implementation in December 2026~\citep{li2026textgrain,openai2026reference}, aiming to preserve generation quality while calibrating watermark mutual information to next-token entropy.
In their evaluation, \citet[Section~5.5]{li2026textgrain} report $80.37\%$ detection power when synonym substitution is attempted independently with probability $0.2$ (changing roughly $6\%$ of words on longer passages with $\beta=0.68$). Because that setup changes roughly one third as many words under a higher watermark strength and longer passages, its detection rate is not directly comparable to our $20\%$-budget evaluation at $\beta=0.36$.
Independent studies between October and December 2026 analyzed \textgrain{}'s theoretical sparse-editing detection boundaries~\citep{bhattacharyya2026textgrain}, benchmarked unguided random substitution and paraphrasing on an independent reimplementation~\citep{sander2026textseal2}, audited fixed-key false-positive validity~\citep{dao2026valid}, and examined how watermarking affects uncertainty quantification~\citep{chauhan2026grain}.
Complementing those evaluations, we audit OpenAI's official reference implementation under query-free, entropy-weighted word replacement across multiple target model families and unknown target tokenizers.

\section{Background and Threat Model}
\label{sec:background}

We review how OpenAI's \textgrain{} reference implementation pairs an entropy-calibrated generator with a Gamma-tail detector to preserve text quality while enabling provenance verification, and we then formalize our black-box auditing threat model.
\fi

\paragraph{Sliding-window context hashing.}
In \textgrain{}'s paired generator and detector (OpenAI's \texttt{textgrain.py} reference~\citep{li2026textgrain,openai2026reference}), both sides reconstruct the same keyed pseudorandom table from the secret key $k$ and each $L$-token context window\ifworkshop.\else: rows group vocabulary tokens into blocks, columns define alternative sampling distributions whose average recovers the original next-token distribution, and both generation and detection use the first column.\fi{} Let $\Vocab$ be the target tokenizer vocabulary and $w_0, \dots, w_{T_{\mathrm{tgt}}-1} \in \Vocab$ (written $w_{0:T_{\mathrm{tgt}}-1}$) be the generated target token sequence. Let $P_t$ denote the generator's pre-watermark next-token sampling distribution at step $t$ (including any temperature scaling and top-$k$/top-$p$ truncation\ifworkshop\else, suppressing the fixed prompt\fi). At step $t \ge L$, let $c_t = (w_{t-L}, \dots, w_{t-1})$ be the $L$-token context window ($L=3$ by default). Under first-occurrence context deduplication, step $t \ge L$ is an \emph{eligible position} if and only if $c_t \neq c_s$ for all $L \le s < t$; ineligible steps ($t < L$ or repeated $c_t$) sample from $P_t$ unchanged. For each eligible $c_t$, the keyed cryptographic hash \blake{}, seeded by $k$ and $c_t$, deterministically partitions $\Vocab$ into $B=32$ token blocks, mapping each $v \in \Vocab$ to $b(v; c_t) \in \{0,\dots,B-1\}$. It also generates pseudorandom uniform draws $U_{b,\ell}(c_t) \in (0,1)$ for each block--column pair $(b, \ell) \in \{0,\dots,B-1\}\times\{0,\dots,C-1\}$ with $C=64$, mapping 32-bit integers $r \in \{0,\dots,2^{32}-1\}$ to $(r+0.5)/2^{32}$~\citep{li2026textgrain,openai2026reference}.

\paragraph{Entropy-calibrated optimal-transport sampling rule.}
To preserve text quality, the \textgrain{} generator tilts each eligible next-token distribution toward high-scoring blocks with a mutual-information target proportional to next-token entropy (subject to block and column bounds) while preserving the key-averaged distribution. Logarithms are natural (nats) unless a base is written. Let $\Vocab_+ = \{v \in \Vocab : P_t(v) > 0\}$ denote the positive-probability support of $P_t$, with next-token entropy $H(P_t) = -\sum_{v \in \Vocab_+} P_t(v)\log P_t(v)$. \textgrain{} aggregates block masses $m_b = \sum_{v : b(v;c_t)=b} P_t(v)$, lets $B_+$ denote the number of positive-mass blocks ($m_b > 0$), leaves $P_t$ unchanged if $H(P_t) = 0$ or $B_+ = 1$, and defines block-mass entropy $H(m) = -\sum_{b : m_b > 0} m_b \log m_b$. From $U_{b,\ell}(c_t) \in (0,1)$, it computes Gumbel scores $\xi_{b,\ell} = (-\log(-\log U_{b,\ell}(c_t)) - \gamma_{\mathrm{EM}})/(\pi/\sqrt{6})$\ifworkshop\else{} standardized using the continuous Gumbel mean $\gamma_{\mathrm{EM}}$ and standard deviation $\pi/\sqrt{6}$\fi, and collects them into the score table $\Xi$ at $c_t$. It then solves an entropic optimal transport (OT) problem over a $B_+ \times C$ coupling table $\pi$ \ifworkshop\else representing a joint distribution over blocks and columns \fi with row marginals $m_b$ and uniform column marginals $1/C$, maximizing expected Gumbel score $\sum_{b,\ell} \pi_{b,\ell} \xi_{b,\ell}$ via up to $M=5$ regularization-search and Sinkhorn scaling passes followed by exact marginal rounding~\citep{altschuler2017near}. Defining block--column mutual information $\MI(\pi) = \sum_{b : m_b > 0}\sum_{\ell=0}^{C-1} \pi_{b,\ell}\log(C\pi_{b,\ell}/m_b)$ (with $0\log 0 := 0$), \ifworkshop the solver adjusts entropic regularization to target $\MI(\pi) \approx \beta_{\text{cap}}(P_t, m) H(P_t)$,\else the information shared by block and column cannot exceed block entropy $H(m)$ or uniform column entropy $\log C$. The solver therefore adjusts entropic regularization to target $\MI(\pi) \approx \beta_{\text{cap}}(P_t, m) H(P_t)$,\fi{} where the target fraction is
\begin{equation}
  \beta_{\text{cap}}(P_t, m) = \min\!\left(\beta,\; (1-10^{-8})\frac{H(m)}{H(P_t)},\; \frac{\log C}{H(P_t)}\right),
  \label{eq:beta_cap}
\end{equation}
with default $\beta = 0.36$. Here $\beta_{\text{cap}}(P_t, m)$ is a solver target (tolerance $10^{-3}$ or $M=5$ passes), not a hard cap, while marginal rounding preserves exact marginals. Conditioning on column $\ell$ yields a conditional sampling law $\tilde{P}_{t,\ell}(v \mid \Xi) = (P_t(v)/m_{b(v;c_t)}) \cdot C \pi_{b(v;c_t), \ell}$ for $v \in \Vocab_+$ (and $0$ for $v \notin \Vocab_+$); at generation time, \textgrain{} samples from column $\ell=0$ (favoring blocks with larger $\xi_{b,0}$):
\begin{equation}
  \tilde{P}_t(v \mid \Xi) = \tilde{P}_{t,0}(v \mid \Xi) = \frac{P_t(v)}{m_{b(v;c_t)}} \cdot C \pi_{b(v;c_t), 0}.
  \label{eq:embed_law}
\end{equation}
Under a uniform random key (modeling \blake{} as a random function so column draws are exchangeable conditional on the prefix and block partition) and a column-symmetric solver, $\E_{\Xi}[\pi_{b,\ell}] = m_b/C$ for every column $\ell$, so averaging Eq.~\eqref{eq:embed_law} over $\Xi$ recovers $\E_{\Xi}[\tilde{P}_t(v \mid \Xi)] = P_t(v)$ exactly.\ifworkshop\else{} Moreover, $\MI(\pi) = \frac{1}{C}\sum_{\ell=0}^{C-1} D_{\mathrm{KL}}(\tilde{P}_{t,\ell}(\cdot \mid \Xi) \parallel P_t)$, so the mutual-information target calibrates the column-averaged distributional shift rather than bounding the shift at column $0$ for an individual key.\fi

\paragraph{Gamma-tail detection.}
To test whether $w_{0:T_{\mathrm{tgt}}-1}$ aligns with the keyed generator, the paired \textgrain{} detector applies the same deduplication rule to find the $n$ eligible positions $\mathcal{E} \subseteq \{L,\dots,T_{\mathrm{tgt}}-1\}$ with unique $L$-token context windows. Under the null hypothesis $H_0$ (text independent of $k$), distinct context windows supply independent hash draws under the random-function idealization. For each $t \in \mathcal{E}$, the detector computes the same keyed uniform draw $u_t = U_{b(w_t;c_t), 0}(c_t)$\ifworkshop{} and \emph{detector score} $Y_t = -\log(1 - u_t)$.\else. Because both the generator's Gumbel transform and the detector's exponential transform increase monotonically with $u_t$, favoring large generator scores tends to raise the \emph{detector score} $Y_t = -\log(1 - u_t)$ while giving $Y_t$ a tractable null distribution.\fi{} Summing across eligible positions gives $G_n = \sum_{t \in \mathcal{E}} Y_t$. Under $H_0$, idealized i.i.d.\ continuous $\Unif(0,1)$ draws $\{u_t\}_{t \in \mathcal{E}}$ yield $Y_t \stackrel{\text{i.i.d.}}{\sim} \ExpDist(1)$ with mean $1$, so for $n \ge 1$, $G_n \sim \GammaDist(n, 1)$ (mean $n$, standard deviation $\sqrt{n}$) has upper-tail $p$-value
\begin{equation}
  p(n, G_n) = \Prob_{H_0}\!\left(\GammaDist(n, 1) \ge G_n\right) = e^{-G_n} \sum_{i=0}^{n-1} \frac{G_n^i}{i!}.
  \label{eq:gamma_tail}
\end{equation}
For $n = 0$, the detector returns no $p$-value (we set $p(0,0) := 1$ in analysis, while empirical scoring requires at least five eligible positions). It flags the passage at significance level $\alpha$ if $p(n, G_n) < \alpha$ (e.g., $0.01$ or $0.001$), and leaves it undetected when $p(n, G_n) \ge \alpha$ (which corresponds to a lower $G_n$ for fixed $n$).\ifworkshop\else{} We report detector evidence as $-\log_{10} p$, where significance levels $\alpha = 0.01$ and $0.001$ correspond to thresholds $2$ and $3$.\fi
\ifworkshop\else

\paragraph{Detector configuration.}
Our experiments audit this released Python reference configuration, which scores the first occurrence of each $L$-token context and computes the analytical Gamma-tail $p$-value~\eqref{eq:gamma_tail}. By contrast, \citet[Section~3.2]{li2026textgrain} use first-occurrence context--block deduplication (scoring each distinct $(c_t, b(w_t; c_t))$ pair at most once) with $10{,}000$-key Monte Carlo calibration as their default experimental protocol.
\fi

\ifworkshop
\paragraph{Related work and black-box threat model.}
Prior robustness and removal work studied $(L+1)$-token disruption (including target queries or character noise)~\citep{kirchenbauer2023watermark,zhao2024provable,wu2024bypassing,zhang2026character}, per-word entropy edits~\citep{harelcanada2025sandcastles,cai2026understanding}, pinned-tokenizer KGW DP~\citep{liu2026budgeted}, multi-feature localized edits~\citep{nullmark2026skd}, token-window spacing~\citep{zhou2026synthid}, lexical-weighted coverage~\citep{qingyi2026atw}, and \textgrain{} bounds, unguided edits, and calibration~\citep{bhattacharyya2026textgrain,sander2026textseal2,dao2026valid}; these differ from \cwec{}'s repeated updates of uncovered proxy entropy under an unknown tokenizer. In our black-box auditing task, an auditor lacks target weights, logits, tokenizer, vocabulary $\Vocab$, key $k$, and detector queries. Given passage $x$ ($N_{\text{words}}$ words, editable set $\mathcal{W}_{\text{edit}}$) and public $L$, under word-selection budget $\eta\in(0,1)$ it selects $K = \min(|\mathcal{W}_{\text{edit}}|, \max(1, \mathrm{round}(\eta N_{\text{words}})))$ words via proxy model $Q$ and infilling model $\mathcal{R}$ (cross-family in Section~\ref{sec:experiments}) for contextual replacements intended to preserve meaning, producing $x'$ with post-edit $(n', G'_{n'})$ evaluated directly via $p(n', G'_{n'}) \ge \alpha$ alongside similarity and perplexity.
\else
\paragraph{Black-box threat model.}
To stress-test how well the paired generator and detector retain watermark evidence under bounded edits, we study a black-box auditing task in which an auditor (referred to in formal security terms as the adversary) selects a bounded fraction of words for contextual replacements intended to preserve meaning so that the edited passage goes undetected ($p \ge \alpha$). The selection objective itself contains no formal semantic constraint; instead, our evaluation measures embedding similarity and perplexity separately from detector non-detection. The auditor receives a watermarked passage $x$ containing $N_{\text{words}}$ word spans from the target model and knows the public context length $L$ ($L=3$ in \textgrain{}). It has \emph{no access} to the target model's weights, logits, tokenizer, vocabulary $\Vocab$, or secret key $k$, and makes no queries to the paired watermark detector. Instead, it uses an independently chosen proxy model $Q$ (with its own tokenizer and vocabulary $\Vocab_Q$) and an infilling model $\mathcal{R}$.

While $N_{\text{words}}$ counts all extracted word spans when setting the budget, only words passing the lexical and token-alignment filters in Section~\ref{sec:theory} are eligible for selection; let $\mathcal{W}_{\text{edit}}$ denote their indices. Under a nominal word-selection budget $\eta \in (0,1)$, the auditor selects $K = \min(|\mathcal{W}_{\text{edit}}|, \max(1, \mathrm{round}(\eta N_{\text{words}})))$ words for attempted contextual replacement by $\mathcal{R}$ (since individual attempts may go unresolved or return multi-word substitutes, we report realized word edit distance separately) to produce an edited passage $x'$, whose post-edit eligible position count and summed detector score are denoted $n'$ and $G'_{n'}$. For a fixed eligible count $n'$, reducing $G'_{n'}$ monotonically lowers the detection statistic $-\log_{10} p(n', G'_{n'})$ and increases $p(n', G'_{n'})$. Because editing can also change $n'$, we evaluate each edited passage directly via its post-edit statistic $-\log_{10} p(n', G'_{n'})$, treating $x'$ as undetected when $p(n', G'_{n'}) \ge \alpha$. Section~\ref{sec:setup} specifies the cross-family model pairings used in our experiments. Next, we analyze how to select these $K$ words using $Q$ and $L$.
\fi

%% file: sections/theory_method.tex
\section{Theory and Method: Cascaded Window-Entropy Cover (\cwec{})}
\label{sec:theory}

\ifworkshop Because \textgrain{} sets its mutual-information target with next-token entropy (subject to block/column bounds), we analyze surprisal vs.\ entropy, overlapping windows, and expected score reduction under explicit assumptions; full proofs appear in the extended version (Appendix~A).\else The \textgrain{} generator sets its mutual-information target according to next-token entropy (subject to block and column bounds), so an auditor aims to identify uncertain positions and account for how many of them each edit can affect. Two difficulties arise: observed token surprisal is a noisy indicator of next-token uncertainty, and nearby edits affect overlapping sliding-window contexts. Below we analyze both issues, connect covered target entropy to expected excess detector evidence under explicit assumptions, and then instantiate the resulting coverage objective using a separate proxy model. Full proofs are provided in Appendix~\ref{app:proofs}.\fi{}

\begin{proposition}[Marginal Invariance of Token Surprisal]
\label{prop:surprisal}
Let $\Xi$ denote the key-derived pseudorandom score table at an eligible context window $c_t$ (independent of the prefix under the random-function idealization because $c_t$ is a first occurrence), let $P_t$ be any next-token distribution over the finite vocabulary $\Vocab$ conditioned on the prefix, and let $\tilde{P}_t(\cdot \mid \Xi)$ be an exactly marginal-preserving watermark sampling law conditioned on the prefix, $P_t$, and the block partition such that $\E_{\Xi}[\tilde{P}_t(v \mid \Xi)] = P_t(v)$ for all $v \in \Vocab$ (such as \textgrain{}'s rounded OT sampling law in Eq.~\eqref{eq:embed_law}, assuming exchangeability across the $C$ score columns conditional on the prefix and partition, and column symmetry of the solver). Then:
\begin{enumerate}[leftmargin=*,itemsep=1pt,topsep=2pt]
  \item \textbf{Zero marginal surprisal shift:} For any function $g: \Vocab_+ \to \R$, $\E_{\Xi, W_t \sim \tilde{P}_t(\cdot \mid \Xi)}[g(W_t)] = \E_{W_t \sim P_t}[g(W_t)]$. In particular, for token surprisal $I_t = -\log P_t(W_t)$ (defined on $\Vocab_+$), the expected token surprisal $\E[I_t] = H(P_t)$ and the entire marginal distribution of $I_t$ are identical to unwatermarked generation.
  \item \textbf{Token surprisal need not order positions by next-token entropy:} Compare a binary uniform split $P_t = (\tfrac{1}{2}, \tfrac{1}{2})$ on two tokens placed in distinct blocks against a binary distribution approaching concentration on one token, $P'_t = (1-\varepsilon, \varepsilon)$ with $\varepsilon \in (0, \tfrac{1}{2})$. On $P_t$, every sampled token has constant surprisal $I_t = \log 2 \approx 0.693$ nats while next-token entropy is $H(P_t) = \log 2$ (allowing a positive mutual-information target proportional to $H(P_t)$). Conversely, on $P'_t$, the rare token carries unboundedly large token surprisal $I'_t = -\log \varepsilon \to \infty$ as $\varepsilon \to 0$, while next-token entropy, and hence any entropy-calibrated mutual-information target $O(\beta H(P'_t))$, vanishes as $H(P'_t) = O(\varepsilon \log(1/\varepsilon)) \to 0$.
\end{enumerate}
\end{proposition}

\ifworkshop
\noindent\emph{Proof sketch.} Part~(1) follows from linearity of expectation and $\E_\Xi[\tilde{P}_t(\cdot\mid\Xi)] = P_t$ on $\Vocab_+$. Part~(2) evaluates $H(P_t) = \log 2$ vs.\ $H(P'_t) = -\varepsilon\log\varepsilon - (1-\varepsilon)\log(1-\varepsilon) \to 0$, showing that token surprisal $-\log P_t(w_t)$ need not order positions by next-token entropy $H(P_t)$. \hfill$\square$
\fi

\ifworkshop Proposition~\ref{prop:surprisal} shows that marginal invariance rules out a key-averaged surprisal shift, yet a single token can carry high surprisal despite low entropy; moreover, per-position selection ignores sliding-window overlap (replacing one target token can change its own lookup and up to $L$ subsequent context hashes). Lacking the target model and tokenizer, \cwec{} uses an independent proxy model $Q$ (vocabulary $\Vocab_Q$) to tokenize $x$ into $q_{0:T-1}$ and compute \emph{proxy entropy} $\hat{H}_t := -\sum_{v \in \Vocab_Q} Q(v \mid q_{<t})\log Q(v \mid q_{<t})$ and \emph{proxy surprisal} $\hat{I}_t := -\log Q(q_t \mid q_{<t})$ ($\hat{H}_0 = \hat{I}_0 = 0$), mapping each editable word $j \in \mathcal{W}_{\text{edit}}$ to its first overlapping proxy token $s_j$.\else Proposition~\ref{prop:surprisal} shows that marginal invariance rules out a key-averaged shift in target token surprisal $-\log P_t(W_t)$, and although surprisal can still outperform random selection, a single sampled token can carry high surprisal despite low next-token entropy. Moreover, a black-box auditor does not observe $P_t$ and instead relies on proxy estimates, adding further approximation error. Selecting words independently by per-position entropy also ignores \textgrain{}'s sliding context window: replacing one target token without shifting surrounding token boundaries can change its own keyed lookup and the context hashes of up to $L$ subsequent positions (forming a \emph{coverage window} of up to $L+1$ positions, while first-occurrence context deduplication can separately alter eligibility farther downstream), so nearby edits overlap. Because the auditor lacks the target model and its tokenizer, \cwec{} uses an independent proxy model $Q$ (vocabulary $\Vocab_Q$) to tokenize the passage into $q_{0:T-1}$ of length $T$ and estimate per-position entropy and surprisal. For each $t \ge 1$ with prefix $q_{<t} = (q_0,\dots,q_{t-1})$, define the \emph{proxy entropy} $\hat{H}_t := -\sum_{v \in \Vocab_Q} Q(v \mid q_{<t})\log Q(v \mid q_{<t})$ and \emph{proxy surprisal} $\hat{I}_t := -\log Q(q_t \mid q_{<t})$, with $\hat{H}_0 = \hat{I}_0 = 0$ because token $0$ has no preceding context. Mapping each editable word $j \in \mathcal{W}_{\text{edit}}$ to its first overlapping proxy token index $s_j \in \{0,\dots,T-1\}$ gives every candidate a fixed pre-replacement interval even when a word spans multiple subwords, allowing us to formulate word selection as weighted coverage over fixed proxy-token coverage windows.\fi

\begin{theorem}[Monotone Submodularity and $(1-1/e)$-Approximation of Unpenalized Weighted Coverage]
\label{thm:submodular}
Let $T \ge 1$ be the proxy token length of a passage, $L \ge 1$ be the assumed context length, and $\mathcal{W}_{\text{edit}}$ index editable words with fixed first proxy token indices $s_j \in \{0,\dots,T-1\}$. Define each word's proxy coverage window
\begin{equation}
  C(j) = \bigl\{s_j,\, s_j + 1,\, \dots,\, \min(T-1,\, s_j + L)\bigr\}, \qquad |C(j)| \le L + 1.
  \label{eq:cascade_set}
\end{equation}
For any nonnegative per-token weights $a_t \ge 0$ (in \cwec{}, proxy entropies $a_t = \hat{H}_t$ with $\hat{H}_0 = 0$), define the unpenalized weighted coverage objective
\begin{equation}
  F(S) = \sum_{t \in \bigcup_{j \in S} C(j)} a_t.
  \label{eq:submodular_obj}
\end{equation}
Then $F : 2^{\mathcal{W}_{\text{edit}}} \to \R_{\ge 0}$ is normalized ($F(\emptyset)=0$), monotone nondecreasing, and submodular: for all $A \subseteq B \subseteq \mathcal{W}_{\text{edit}}$ and $j \notin B$,
\begin{equation}
  F(A \cup \{j\}) - F(A) \ge F(B \cup \{j\}) - F(B).
  \label{eq:diminishing_returns}
\end{equation}
Consequently, for any word-selection budget $1 \le K \le |\mathcal{W}_{\text{edit}}|$, exact marginal-gain greedy selection $j^* \in \arg\max_{j \notin S} [F(S \cup \{j\}) - F(S)]$ returns $S_{\mathrm{greedy}}$ satisfying~\citep{nemhauser1978analysis}:
\begin{equation}
  F(S_{\mathrm{greedy}}) \ge \left(1 - \frac{1}{e}\right) \max_{|S| \le K} F(S).
  \label{eq:nemhauser}
\end{equation}
\end{theorem}

\ifworkshop
\noindent\emph{Proof sketch.} $F(S)$ is a weighted coverage function with $a_t \ge 0$, giving~\eqref{eq:diminishing_returns} and~\eqref{eq:nemhauser}~\citep{nemhauser1978analysis} (exact interval DP~\citep{cohen2019interval} also maximizes $F(S)$ for fixed selection size $K$; Thm.~\ref{thm:submodular} bounds the greedy coverage objective). \textbf{Scope:} Eq.~\eqref{eq:nemhauser} holds for unpenalized proxy coverage; transfer to the target model is empirical (Sec.~\ref{sec:experiments}). \hfill$\square$
\else
For example, when $L=3$, two editable words starting at proxy tokens $s_{j_1}=2$ and $s_{j_2}=4$ have coverage windows $C(j_1) = \{2,3,4,5\}$ and $C(j_2) = \{4,5,6,7\}$. Selecting $j_1$ first covers tokens $4$ and $5$, so $j_2$'s marginal gain counts only the uncovered entropy at tokens $6$ and $7$ rather than double-counting the overlap.
This coverage objective admits two black-box solvers: greedy selection is simple, carries the $(1-1/e)$ guarantee of Theorem~\ref{thm:submodular}, and extends to non-interval coverage sets, while exact 1D interval dynamic programming (DP) finds the global optimum over fixed intervals~\citep{cohen2019interval} and serves as our optimization reference in Section~\ref{sec:coverage_decomp}. Both optimization results concern the proxy token sequence. Whether selected words change the corresponding target-token contexts depends on tokenization (subword tokenizers can share a first token across lexically distinct words, multi-token replacements can shift sequence length, and positions $t < L$ lack full detector history) and on the replacements produced by the infilling model. We test this transfer empirically in Section~\ref{sec:experiments}.
\fi

\ifworkshop Theorem~\ref{thm:submodular} bounds proxy coverage; next we relate covered target entropy to expected detector score under aligned positions $r_j$ and target windows $D(j)=\{r_j,\dots,\min(T_{\mathrm{tgt}}-1,r_j+L)\}$, $D(S)=\bigcup_{j\in S}D(j)$.\else Theorem~\ref{thm:submodular} bounds the proxy entropy covered by greedy selection. Under the null hypothesis $H_0$, each eligible target position contributes expected detector score $1$, whereas watermarking adds expected excess evidence $\Delta_t = \E[Y_t] - 1$ above that baseline. If editing removes this excess at covered positions, the remaining expected evidence comes from uncovered positions. To formalize this relationship, we consider an idealized setting in which each selected word $j \in S$ aligns with a target-token position $r_j \in \{0,\dots,T_{\mathrm{tgt}}-1\}$, with target coverage window $D(j) = \{r_j, \dots, \min(T_{\mathrm{tgt}}-1, r_j + L)\}$ and union $D(S) = \bigcup_{j \in S} D(j)$.\fi

\begin{proposition}[Expected Detector-Score Reduction under Fixed Eligibility]
\label{prop:gamma}
Let $\mathcal{E} \subseteq \{L,\dots,T_{\mathrm{tgt}}-1\}$ be the $n = |\mathcal{E}|$ eligible target positions in a watermarked token sequence with positive total next-token entropy $\sum_{t \in \mathcal{E}} H(P_t) > 0$, let $D(S) = \bigcup_{j \in S} D(j)$ be the covered target-token set, and let $Y_t$ and $Y'_t$ denote the detector scores at aligned target position $t$ before and after editing. Taking expectations under the joint watermark-generation and editing process conditional on the alignment, edit selection $S$, target entropies $\{H(P_t)\}_{t \in \mathcal{E}}$, and eligibility information, let $\Delta_t = \E[Y_t] - 1 \ge 0$ be the per-position excess expected detector score. Assume: (i)~\emph{fixed aligned eligibility} $\mathcal{E}' = \mathcal{E}$ ($n'=n$); (ii)~\emph{per-position linear entropy bounds} $\underline{\kappa} H(P_t) \le \Delta_t \le \overline{\kappa} H(P_t)$ with $0 < \underline{\kappa} \le \overline{\kappa}$; and (iii)~\emph{null mean at covered positions}, where every covered position $t \in \mathcal{E} \cap D(S)$ satisfies $\E[Y'_t] = 1$ while surviving positions $t \in \mathcal{E} \setminus D(S)$ retain $\E[Y'_t] = \E[Y_t]$. Defining the covered target-entropy fraction $\rho(S) = \bigl(\sum_{t \in \mathcal{E} \cap D(S)} H(P_t)\bigr) / \bigl(\sum_{t \in \mathcal{E}} H(P_t)\bigr)$, the post-edit expected excess summed detector score satisfies
\begin{equation}
  \E[G'_n] - n = \sum_{t \in \mathcal{E} \setminus D(S)} \Delta_t \;\le\; \left(1 - \frac{\underline{\kappa}}{\overline{\kappa}}\,\rho(S)\right) \bigl(\E[G_n] - n\bigr).
  \label{eq:gamma_collapse}
\end{equation}
In the equal-constant special case ($\underline{\kappa} = \overline{\kappa}$), both the expected excess and the expected standardized detector $z$-score $\E[(G'_n - n)/\sqrt{n}]$ contract by the factor $1 - \rho(S)$\ifworkshop.\else{} (e.g., covering three quarters of eligible target entropy leaves one quarter of expected excess score).\fi
\end{proposition}

\ifworkshop
\noindent\textbf{Limits of the model.} Proposition~\ref{prop:gamma} is an idealized expectation model whose per-position bounds are not measured directly (same-block tokens have zero block-level shift, concentrated distributions can scale with $d(P_t)=1-\max_v P_t(v)$~\citep{bhattacharyya2026textgrain}, two distinct fixed tokens sharing $c_{r_j}$ collide with probability $1/B$, a changed context can match another passage context-token pair, and deduplication shifts $\mathcal{E}\to\mathcal{E}'$). Our experiments test whether larger planned proxy-entropy coverage lowers detector scores.
\else
\noindent\textbf{Limits of the model.} Proposition~\ref{prop:gamma} describes expected detector scores under fixed eligibility and the stated per-position bounds, which we do not measure directly, rather than giving a worst-case bound on realized $p$-values or evasion rate. For example, under a particular block partition, two equiprobable tokens assigned to the same block have positive next-token entropy $H(P_t)$ but zero block-level watermark shift, and \citet{bhattacharyya2026textgrain} show that per-position expected shifts scale with $\sqrt{d(P_t)\min\{d(P_t),\beta H(P_t)\}}$ (where $d(P_t) = 1 - \max_v P_t(v)$), so a uniform positive constant $\underline{\kappa}$ need not hold on concentrated distributions. On the reference \textgrain{} detector, three additional effects depart from Assumptions~(i) and~(iii): an edited token can retain its original block under the unchanged context ($1/B$ collision probability for two distinct fixed tokens under a random partition), a changed context can reproduce an existing watermarked context--token pair, and first-occurrence deduplication can shift downstream eligibility ($\mathcal{E} \to \mathcal{E}'$, $n \to n'$; detailed in Appendix~\ref{app:proofs}). Our experiments therefore test whether larger planned proxy-entropy coverage is associated with lower observed detector scores.
\fi

Because the target entropies and target-token windows in Proposition~\ref{prop:gamma} are unavailable to the auditor, \cwec{} substitutes proxy entropies and proxy-token windows from $Q$ and tests empirically whether the resulting selections weaken detection.

\paragraph{The \cwec{} Algorithm.}
\ifworkshop
\else
Using a small cross-family proxy model $Q$ (with $\hat{H}_0 = \hat{I}_0 = 0$), unpenalized greedy selection over $F(S)$ achieves at least $1-1/e$ of the maximum covered proxy entropy by Theorem~\ref{thm:submodular} and assigns zero marginal gain to proxy token positions already covered by earlier selections. However, words within a local window can offer comparable marginal entropy gains while differing in the risk of changing meaning: replacing a predictable word (low first-token proxy surprisal $\hat{I}_{s_j}$) immediately preceding a high-entropy span may preserve more of the passage's meaning than replacing a rare technical noun (high $\hat{I}_{s_j}$) inside that span. \cwec{} therefore introduces a surprisal-penalty weight $\lambda \ge 0$ (set to $\lambda = 0.15$ by default) and optimizes the penalized proxy objective $F_\lambda(S) = F(S) - \lambda \sum_{j \in S} \hat{I}_{s_j}$ using a \emph{surprisal-regularized greedy heuristic}:
\begin{equation}
  \mathrm{score}(j \mid S) = \sum_{t \in C(j) \setminus \mathcal{U}} \hat{H}_t \;-\; \lambda \hat{I}_{s_j}, \qquad \mathcal{U} = \bigcup_{i \in S} C(i).
  \label{eq:cwec_score}
\end{equation}
Because $-\lambda \hat{I}_{s_j}$ is an additive (modular) penalty applied at every greedy step (not merely a tie-breaker), subtracting $\lambda\sum_{j\in S}\hat{I}_{s_j}$ preserves submodularity but can destroy monotonicity. Accordingly, the $(1-1/e)$ guarantee of Theorem~\ref{thm:submodular} applies strictly to unpenalized \cwec{} ($\lambda=0$). We adopt greedy selection as our default solver (Algorithm~\ref{alg:cwec}) because it requires $O(K|\mathcal{W}_{\text{edit}}|L)$ scoring work across $K$ candidate scans and extends directly to non-interval coverage sets where 1D dynamic programming does not apply. Sorting candidate windows $C(j)$ by start index $s_j$ also puts their right endpoints $e_j = \min(T-1, s_j+L)$ in nondecreasing order (including windows clipped at $T-1$), allowing 1D interval DP~\citep{cohen2019interval} (\textbf{\cwec{}-Exact-DP}) to maximize the same black-box objective $F_\lambda(S)$ globally over subsets of size exactly $K$ in $O(K|\mathcal{W}_{\text{edit}}|^2)$ time using the same proxy model $Q$ (for $\lambda=0$, monotonicity makes $|S|=K$ equivalent to $|S|\le K$, whereas for $\lambda>0$ fixing $|S|=K$ keeps attempted replacement budgets matched across methods). Section~\ref{sec:coverage_decomp} compares both solvers empirically and evaluates how $\lambda$ trades planned proxy-entropy coverage against embedding similarity. Unlike the surprisal-only baseline \surptopk{}, which ranks words by maximum proxy surprisal across their overlapping tokens, \cwec{} \emph{penalizes} first-token proxy surprisal $\hat{I}_{s_j}$ while maximizing uncovered proxy entropy across each coverage window.

\paragraph{Word alignment and contextual replacement.}
In Algorithm~\ref{alg:cwec}, \mbox{\textsc{TokenizeAndAlign}}$(Q, x)$ tokenizes passage $x$ with proxy model $Q$ into $q_{0:T-1}$, extracts the $N_{\text{words}}$ word spans in $x$ (matching ASCII letters, digits, hyphens, and apostrophes, including curly apostrophes), and maps each word by character-span overlap to its overlapping proxy tokens $\mathrm{tok}(j)$ and first overlapping proxy token $s_j \in \{0,\dots,T-1\}$. The editable word set $\mathcal{W}_{\text{edit}}$ keeps words with nonempty proxy-token overlap and at least two alphabetic characters, while excluding words with digits, all-caps acronyms, mixed-case identifiers (such as \textgrain{}), and words capitalized after the start of a sentence. When multiple words tie in the greedy argmax (line~10), we select the smallest word index. Second, \mbox{\textsc{ContextualInfill}}$(\mathcal{R}, x, S)$ marks each selected word $j \in S$ inline in source order and queries the infilling model $\mathcal{R}$ for JSON-formatted replacements intended to preserve grammar and meaning (without a formal semantic acceptance constraint). It runs a greedy first pass at temperature $0.0$, followed by one retry at temperature $0.5$ and $\text{top-}p=0.95$ for missed or echoed slots, accepting lexically distinct replacements of up to three whitespace-separated words and leaving unresolved slots unchanged. Section~\ref{sec:setup} and Appendix~\ref{app:impl} document implementation details for the main benchmarks and a supplementary $16$-passage diagnostic.
\fi

\begin{algorithm}[t]
\caption{\textbf{CWEC}: Cascaded Window-Entropy Cover}
\label{alg:cwec}
\ifworkshop\footnotesize\fi
\begin{algorithmic}[1]
\Require Watermarked passage $x$; word-selection budget $\eta \in (0,1)$; context length $L$; penalty $\lambda \ge 0$; proxy model $Q$; infilling model $\mathcal{R}$.
\Ensure Edited passage $x'$.
\State $(q_{0:T-1},\, N_{\text{words}},\, \mathcal{W}_{\text{edit}},\, \{s_j\}_{j \in \mathcal{W}_{\text{edit}}}) \gets \textsc{TokenizeAndAlign}(Q, x)$
\State $(\hat{H}_0,\, \hat{I}_0) \gets (0,\, 0)$
\For{$t = 1$ to $T - 1$}
  \State $\hat{H}_t \gets -\sum_{v \in \Vocab_Q} Q(v \mid q_{<t}) \log Q(v \mid q_{<t}), \qquad \hat{I}_t \gets -\log Q(q_t \mid q_{<t})$
\EndFor
\State $K \gets \min\!\bigl(|\mathcal{W}_{\text{edit}}|,\, \max(1, \mathrm{round}(\eta N_{\text{words}}))\bigr)$
\State $C(j) \gets \{s_j, \dots, \min(T-1, s_j + L)\}$ \textbf{for all} $j \in \mathcal{W}_{\text{edit}}$
\State $S \gets \emptyset, \quad \mathcal{U} \gets \emptyset$
\For{$r = 1$ to $K$}
  \State $j^* \gets \arg\max_{j \in \mathcal{W}_{\text{edit}} \setminus S} \Bigl(\sum_{t \in C(j) \setminus \mathcal{U}} \hat{H}_t - \lambda \hat{I}_{s_j}\Bigr)$
  \State $S \gets S \cup \{j^*\}, \quad \mathcal{U} \gets \mathcal{U} \cup C(j^*)$
\EndFor
\State $x' \gets \textsc{ContextualInfill}(\mathcal{R}, x, S)$
\State \Return $x'$
\end{algorithmic}
\end{algorithm}
\ifworkshop\else\FloatBarrier\fi

%% file: sections/experiments.tex
\section{Empirical Evaluation}
\label{sec:experiments}

\ifworkshop
\else

Our evaluation addresses four questions: (1)~does \cwec{} improve black-box evasion at comparable edit rates across model families and budgets (Section~\ref{sec:roihu}); (2)~how much does entropy weighting contribute beyond unweighted window coverage, and how closely does greedy selection track exact 1D interval DP (Section~\ref{sec:coverage_decomp}); (3)~does the advantage transfer to other sliding-window watermarks (Section~\ref{sec:cross_wm}); and (4)~how sensitive is performance to assumed coverage width $W_{\text{cover}}$, watermark strength $\beta$, and surprisal penalty $\lambda$ (Section~\ref{sec:ablation_perm})? After defining metrics, suites, baselines, and statistical tests (Section~\ref{sec:setup}), we answer each question in turn. Appendix~\ref{app:impl} reports a supplementary $16$-passage single-model diagnostic that enables lexical fallbacks solely to hold changed source-slot fractions identical across methods.

\subsection{Benchmarks, Baselines, and Evaluation Metrics}
\label{sec:setup}

\paragraph{Shared evaluation metrics.}
Across our cross-family experiments, we evaluate watermark evasion and continuous detector evidence alongside embedding similarity and editing cost, and use context-survival and pre-replacement coverage metrics to analyze mechanism (Appendix~\ref{app:impl} documents three diagnostic-specific metric variants used in the supplementary $16$-passage check):
\begin{itemize}[leftmargin=*,itemsep=1pt,topsep=2pt]
  \item \textbf{Evasion rate (attack success rate, ASR@0.01 / ASR@0.001, $\uparrow$):} the percentage of passages crossing the detection threshold ($p \ge \alpha$, classified as undetected) at $\alpha \in \{0.01, 0.001\}$. We report evasion rates over all passages and separately over the subset detected before editing at $\alpha=0.01$.
  \item \textbf{$-\log_{10} p$ ($\downarrow$):} negative base-10 log detector $p$-value. Whereas ASR counts threshold crossings, mean $-\log_{10} p$ also captures evidence reductions among passages that remain on the same side of the threshold; lower values indicate weaker watermark evidence.
  \item \textbf{Embedding cosine similarity (BGE Sim., $\uparrow$):} cosine similarity of $L_2$-normalized \texttt{BAAI/\allowbreak bge-\allowbreak base-\allowbreak en-v1.5}~\citep{xiao2023bge} passage embeddings using \texttt{[CLS]}-token pooling. Embedding similarity measures closeness in representation space and does not guarantee factual preservation.
  \item \textbf{Normalized word edit distance (Word Lev.):} the word-level Levenshtein distance between lowercased extracted word spans of original and edited passages divided by original word count, measuring realized editing cost across substitutions, insertions, and deletions.
  \item \textbf{Log-perplexity change ($\Delta\log\text{PPL}$, $\downarrow$):} the natural-log perplexity of the edited passage minus that of the original passage, evaluated by the infilling model (a causal language model, LM).
  \item \textbf{Eligible-context survival (Elig.\ Surv., $\downarrow$):} the percentage of originally eligible context--token pairs $(c_t, w_t)$ ($t \in \mathcal{E}$) that appear identically at an eligible position anywhere in the edited passage.
  \item \textbf{Planned proxy entropy coverage (Cov.\ $H$, $\uparrow$) and normalized covered-token count (Cov.\ Tok, $\uparrow$):} both describe proxy-token positions covered by selected words before replacement. Cov.\ $H$ is the fraction of total proxy entropy $\sum_{t=1}^{T-1} \hat{H}_t$ covered ($\hat{H}_0 = 0$); Cov.\ Tok divides the count of covered proxy positions (including position $0$ when covered) by the $T-1$ positions with a preceding token (a normalization that can exceed $100\%$ on short sequences).
\end{itemize}

\paragraph{Benchmark suites and cross-family model pairing.}
We conduct three cross-family benchmark suites (plus a same-model coverage-width check in Section~\ref{sec:ablation_perm} and a supplementary $16$-passage fixed-slot diagnostic in Appendix~\ref{app:impl}). Across all three cross-family suites, target passages are generated between $60$ and $165$ new tokens using temperature $0.85$, $\text{top-}k = 100$, and $\text{top-}p = 0.95$; all generated and edited passages meet the five-scored-position threshold ($100\%$ scorable):
\begin{itemize}[leftmargin=*,itemsep=1pt,topsep=2pt]
  \item \textbf{Main multi-model and coverage-decomposition suite:} $150$ distinct prompts drawn from the Colossal Clean Crawled Corpus (C4) news domain~\citep{raffel2020t5}, arXiv abstracts, and Explain Like I'm Five (ELI5)~\citep{fan2019eli5} across three target models, namely \texttt{alpindale/}\allowbreak\texttt{Mistral-7B-v0.2-hf}~\citep{jiang2023mistral}, \texttt{NousResearch/}\allowbreak\texttt{Meta-Llama-3.1-}\allowbreak\texttt{8B-Instruct}~\citep{dubey2024llama3}, and \texttt{Qwen/}\allowbreak\texttt{Qwen2.5-7B-Instruct}~\citep{qwen25_2024}, yielding $N=450$ watermarked passages under \texttt{textgrain.py} ($L=3, B=32, C=64, \beta=0.36$) and $450$ unwatermarked control passages.
  \item \textbf{Cross-watermark suite:} $N=90$ watermarked passages per scheme on Mistral-7B (using a deterministic $90$-prompt subset of the main $150$-prompt manifest, with all three detectors evaluated on the same $90$ unwatermarked control passages and one fixed benchmark key per scheme and context configuration) across \textgrain{} ($L=3, B=32, C=64, \beta=0.36$), exact-binomial KGW~\citep{kirchenbauer2023watermark} (deduplicated $L=3$ contexts, green-list fraction $\gamma=0.25$, post-truncation logit bias $\delta=2.0$, scored via the exact binomial upper-tail $p$-value on green-token hits), and Aaronson Gumbel-max~\citep{aaronson2023watermarking} (deduplicated $L=3$ contexts, scored via the Gamma-tail test on $-\log(1-u_t)$).
  \item \textbf{Cross-family ablation suite:} $N=60$ passages per setting on Mistral-7B (using a deterministic $60$-prompt subset of the main manifest) sweeping true context length $L$, assumed coverage width $W_{\text{cover}}$ (default $L+1$), watermark strength $\beta$, and surprisal penalty $\lambda$ at a $15\%$ word-selection budget.
\end{itemize}

For each target model in these three suites, we select a proxy model and an infilling model from outside the target model's family (using one fixed benchmark secret key per scheme and context configuration across suites). Mistral-7B and Llama-3.1-8B use \texttt{Qwen2.5-0.5B-Instruct} as the proxy model and \texttt{Qwen2.5-7B-Instruct} as the infilling model, whereas Qwen2.5-7B uses \texttt{SmolLM2-1.7B-\allowbreak Instruct}~\citep{allal2025smollm2} as the proxy model and \texttt{Meta-Llama-3.1-\allowbreak 8B-Instruct} as the infilling model. In these three evaluations, $\mbox{\textsc{ContextualInfill}}(\mathcal{R}, x, S)$ runs a greedy first pass (temperature $0.0$) for JSON-formatted contextual replacements intended to preserve grammar and meaning (up to three whitespace-separated words), retries missed or echoed slots once at temperature $0.5$ ($\text{top-}p = 0.95$), and leaves unresolved slots unchanged.

\paragraph{Baselines and statistical tests.}
We compare \textbf{\cwec{}} ($L=3, W_{\text{cover}}=4, \lambda=0.15$) and its unpenalized variant ($\lambda=0$) against five primary baselines:
\begin{itemize}[leftmargin=*,itemsep=1pt,topsep=2pt]
  \item \textbf{Random:} samples $K$ editable words uniformly from $\mathcal{W}_{\text{edit}}$.
  \item \textbf{\enttopk{}:} selects the $K$ words with the highest first-proxy-token entropy $\hat{H}_{s_j}$, without updating coverage after each selection.
  \item \textbf{\surptopk{}:} inspired by \sira{}~\citep{cheng2025sira}; selects the $K$ words with the highest maximum proxy surprisal $\max_{t \in \mathrm{tok}(j)} \hat{I}_t$ across their overlapping proxy tokens $\mathrm{tok}(j)$.
  \item \textbf{SIRA-2Stage:} adapts \citet{cheng2025sira}'s two-stage reference-paraphrase and reconstruction pipeline to the same word-level Top-$K$ budget, selecting the same top-$K$ high-surprisal word slots as \surptopk{} and using a reference paraphrase to guide replacement at those marked slots (exposing original words rather than token-level percentile masking in Algorithm~1 of \citet{cheng2025sira}).
  \item \textbf{Full-Paraphrase:} rewrites the entire passage without a word-selection budget (evaluated in Section~\ref{sec:cross_wm}).
\end{itemize}
Section~\ref{sec:coverage_decomp} additionally evaluates five window-coverage and spacing baselines (including unweighted greedy coverage, \textbf{Uniform-Cover}~\citep{qingyi2026atw}) alongside our exact black-box 1D DP solver (\textbf{\cwec{}-Exact-DP}~\citep{cohen2019interval}), both previewed in Figure~\ref{fig:roihu_pareto_n450}.

For statistical testing in the multi-model benchmark, we report passage-level $95\%$ bootstrap confidence intervals (CIs) for mean $-\log_{10} p$ and exact two-sided passage-level McNemar tests for paired binary evasion outcomes (on $N=450$, and separately on $N=406$ initially detected passages; unadjusted unless noted). For continuous $-\log_{10} p$, we average paired differences within each of the $150$ shared prompts and run $20{,}000$ two-sided sign-flip permutations (minimum $p = 1/20{,}001 \approx 5.0\times 10^{-5}$), accounting for cross-model prompt correlation; passage-level bootstrap CIs and McNemar tests do not adjust for prompt sharing across models, and BGE similarity comparisons use passage-level paired permutations. In Section~\ref{sec:cross_wm}, we apply Holm--Bonferroni correction ($m=3$) across the three watermarking schemes.

\subsection{Multi-Model Evaluation on \textgrain{}}
\label{sec:roihu}

We first ask whether \cwec{} improves black-box evasion over per-word baselines across target model families and word-selection budgets on a benchmark spanning three text domains, beginning with false-positive calibration on unwatermarked controls.

\begin{figure}[!htbp]
\centering
\includegraphics[width=0.98\linewidth]{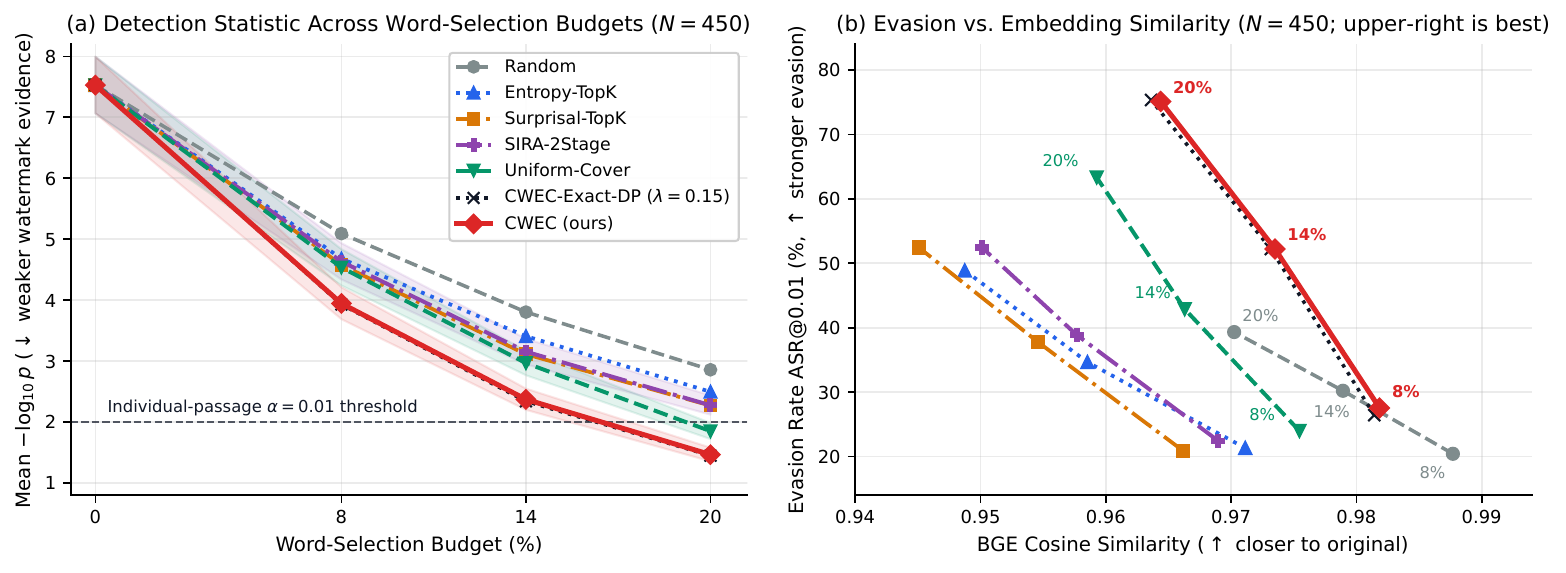}
\caption{Multi-budget evaluation on $450$ \textgrain{} passages across three target model families ($150$ prompts each). \textbf{(a)}~Mean detection statistic $-\log_{10} p$ ($\downarrow$) across word-selection budgets ($0\%, 8\%, 14\%, 20\%$), with shaded $95\%$ bootstrap CIs. \textbf{(b)}~Evasion rate ASR@0.01 ($\uparrow$) versus BGE cosine similarity ($\uparrow$; upper-right is best). Greedy \cwec{} and \cwec{}-Exact-DP nearly overlap.}
\label{fig:roihu_pareto_n450}
\end{figure}

\paragraph{Unwatermarked controls.}
Among $450$ model-generated unwatermarked control passages ($150$ per target model), the reference \textgrain{} detector produced $4/450$ ($0.89\%$) false positives at $\alpha=0.01$ ($0.67\%$ on Mistral-7B, $0.67\%$ on Llama-3.1-8B, and $1.33\%$ on Qwen2.5-7B) and $0/450$ ($0.00\%$) at $\alpha=0.001$, consistent with the nominal thresholds under this benchmark key.

\begin{figure}[!htbp]
\centering
\includegraphics[width=0.98\linewidth]{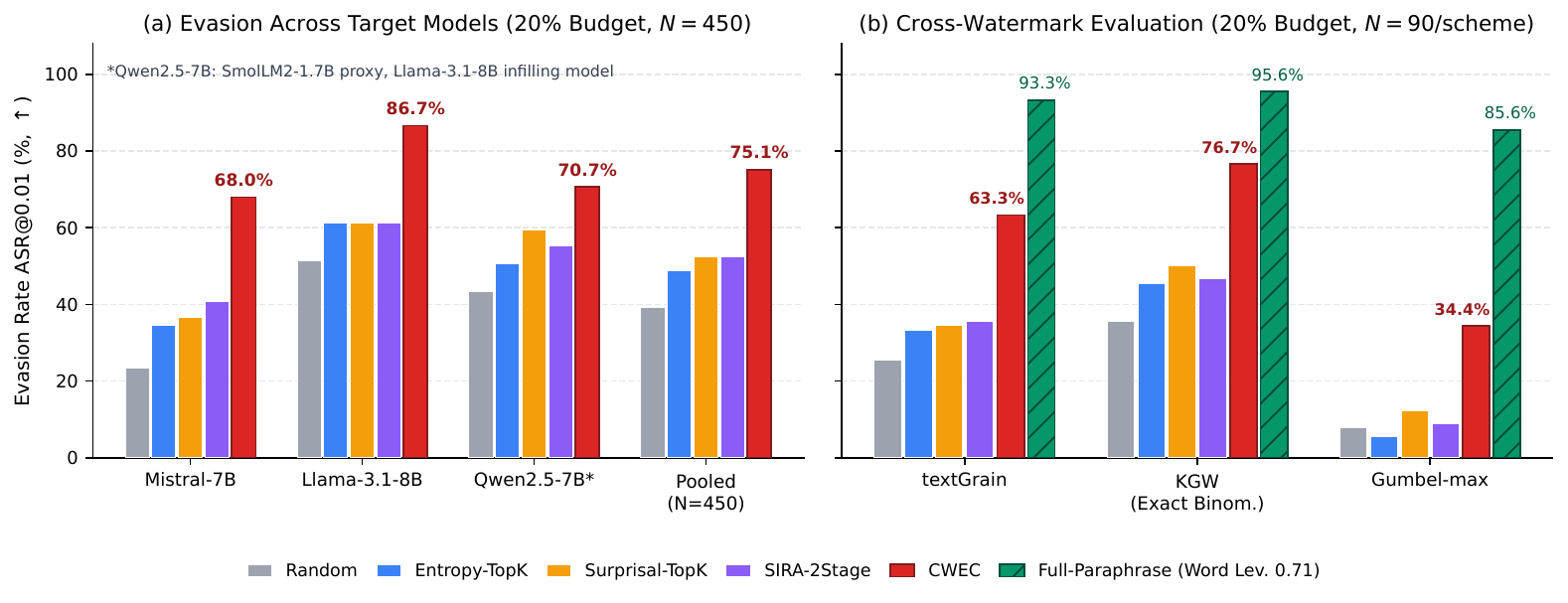}
\caption{Evasion rates (ASR@0.01, $\uparrow$) at a $20\%$ word-selection budget (unconstrained Full-Paraphrase included in (b)). \textbf{(a)}~Per-model results across $450$ \textgrain{} passages ($150$ prompts per target model). \textbf{(b)}~Cross-watermark results on Mistral-7B ($N=90$ passages per scheme).}
\label{fig:roihu_main_wm}
\end{figure}

\paragraph{Evasion across target models ($N=450$; initially detected $N=406$).}
Before editing, the detector flags $406$ of the $450$ watermarked passages at $\alpha=0.01$ (leaving $9.8\%$ initially undetected in Table~\ref{tab:roihu_main}); we report results on all $450$ passages for benchmark comparability and separately on the $406$ initially detected passages. Across all $450$ passages, \cwec{} achieves lower mean $-\log_{10} p$ and higher ASR@0.01 than the four budget-matched baselines in Table~\ref{tab:roihu_main} at each tested budget ($8\%, 14\%, 20\%$; Figure~\ref{fig:roihu_pareto_n450}, Figure~\ref{fig:roihu_main_wm}a, and Table~\ref{tab:roihu_main}). Normalized word edit distances stay closely matched across methods, ranging from $0.187$ to $0.191$ at the $20\%$ budget.

At the $20\%$ budget and $\alpha=0.01$, \cwec{} leaves \textbf{$75.1\%$} of passages undetected, compared with $52.4\%$ for both SIRA-2Stage and \surptopk{}, $48.9\%$ for \enttopk{}, and $39.3\%$ for Random. Its mean $-\log_{10} p$ drops to $1.47$ (with $42.4\%$ eligible-context survival; Table~\ref{tab:p0_coverage}), and at the stricter $\alpha=0.001$ threshold its evasion rate reaches $89.8\%$. Exact paired McNemar tests confirm the ASR@0.01 gain over SIRA-2Stage ($p=2.17\times 10^{-17}$, $128$ vs.\ $26$ discordant pairs) and \surptopk{} ($p=6.69\times 10^{-18}$), and a prompt-clustered permutation test confirms lower mean $-\log_{10} p$ against \surptopk{} ($p = 1/20{,}001 \approx 5.0\times 10^{-5}$).

Among the $406$ initially detected passages at $\alpha=0.01$, \cwec{} reaches \textbf{$72.4\%$ ASR@0.01} (mean $-\log_{10} p = 1.57$), compared with $47.5\%$ for SIRA-2Stage ($p=3.62\times 10^{-17}$), $47.3\%$ for \surptopk{} ($p=6.69\times 10^{-18}$), $43.6\%$ for \enttopk{}, and $33.3\%$ for Random. The same ordering holds separately for each target model across all $150$ passages per model (Figure~\ref{fig:roihu_main_wm}a): on Llama-3.1-8B, \cwec{} reaches $86.7\%$ versus $61.3\%$ for SIRA-2Stage and \surptopk{}; on Qwen2.5-7B, $70.7\%$ versus $55.3\%$ and $59.3\%$; and on Mistral-7B, $68.0\%$ versus $40.7\%$ and $36.7\%$ (with realized Word Lev.\ $0.199$ on Mistral-7B and Llama-3.1-8B, and $0.169$ on Qwen2.5-7B due to more unresolved infilling slots).

\input{tables/roihu_main_table.tex}
\paragraph{Embedding similarity and log-perplexity trade-off.}
At the $20\%$ budget, \cwec{} attains higher mean BGE cosine similarity ($0.9644$; Table~\ref{tab:roihu_main}) than SIRA-2Stage ($0.9501$), \enttopk{} ($0.9487$), and \surptopk{} ($0.9451$), with $p = 1/20{,}001 \approx 5.0\times 10^{-5}$ in paired passage-level permutation tests against each baseline; spreading selections across windows while penalizing high-surprisal words preserves passage embeddings better than targeting surprising or high-entropy words directly. Random retains slightly higher BGE similarity at each budget ($0.9702$ at $20\%$), plausibly because uniform selection often replaces common words with little effect on passage embeddings, at the cost of a $35.8$-percentage-point drop in evasion rate relative to \cwec{}.

All budgeted word-editing methods increase perplexity under the infilling model. At the $20\%$ budget, \cwec{} increases mean log-perplexity by $1.259$ (roughly $3.5$ times the original geometric-mean perplexity), compared with $0.984$ for SIRA-2Stage, $0.994$ for \surptopk{}, and $1.238$ for Random. \cwec{} may raise perplexity more than the surprisal baselines because its penalty favors replacing predictable words (whose substitutes can be less probable under the infilling model), whereas \surptopk{} and SIRA-2Stage preferentially replace words that were already unexpected, consistent with Random's similar perplexity increase.

Table~\ref{tab:roihu_main} leaves open which design choices drive \cwec{}'s gains. We next separate the contributions of downstream window coverage, entropy weighting, overlap updates, and the first-token surprisal penalty, and compare greedy selection against exact optimization of the same proxy objective.

\subsection{Uniform versus Entropy-Weighted Coverage}
\label{sec:coverage_decomp}

\paragraph{Window-coverage baselines and \cwec{} solver variants.}
On the same $450$ \textgrain{} passages at $20\%$ budget (using identical proxy and infilling models), Table~\ref{tab:p0_coverage} compares five window-coverage and spacing baselines against greedy and exact-DP variants of \cwec{}:
\begin{itemize}[leftmargin=*,itemsep=1pt,topsep=2pt]
  \item \textbf{Uniform-Cover} (adapted from anti-text-watermarks~\citep{qingyi2026atw}): greedily maximizes uncovered count $|C(j) \setminus \mathcal{U}|$ with equal weight per position.
  \item \textbf{Uniform-Cover-Surp:} adds the same first-token penalty ($\lambda=0.15$) to uniform weights scaled by passage-mean entropy $\bar{H} = \frac{1}{T-1}\sum_{t=1}^{T-1}\hat{H}_t$, maximizing $\bar{H}|C(j) \setminus \mathcal{U}| - \lambda\hat{I}_{s_j}$.
  \item \textbf{Static-Window-Ent} (inspired by NullMark~\citep{nullmark2026skd}): selects top-$K$ words by static window score $\sum_{t\in C(j)}\hat{H}_t - \lambda\hat{I}_{s_j}$ without subtracting already-covered positions $\mathcal{U}$.
  \item \textbf{Strided-Spacing}~\citep{zhou2026synthid}: selects $K$ evenly spaced editable words.
  \item \textbf{LowSurp-Spaced:} selects lowest-$\hat{I}_{s_j}$ words enforcing spacing $|s_i - s_j| \ge W_{\text{cover}}$, backfilling by lowest surprisal if needed.
\end{itemize}
Alongside default greedy \cwec{} ($\lambda=0.15$), we evaluate unpenalized greedy \cwec{} ($\lambda=0$) and \cwec{}-Exact-DP ($\lambda \in \{0, 0.15\}$; Section~\ref{sec:theory}), which maximizes the same fixed-window proxy objective $F_\lambda(S)$ globally over $|S|=K$ using the same proxy model $Q$. Pre-replacement coverage diagnostics (Cov.\ $H$ and Cov.\ Tok) were logged during this coverage-decomposition pass; the four per-word baselines without window coverage show dashes in Table~\ref{tab:p0_coverage}, while default \cwec{} ($\lambda=0.15$) reports $76.9\%$ Cov.\ $H$ recorded under the same deterministic selection rule with Cov.\ Tok unlogged (dash).

\paragraph{Contribution of entropy weighting.}
Uniform-Cover and unpenalized \cwec{} ($\lambda=0$) share the same windows, replacement procedure, and greedy overlap updates; their only scoring difference is weighting uncovered positions by proxy entropy instead of equal counts, isolating entropy weighting. At the $20\%$ budget, unpenalized \cwec{} leaves $340/450$ passages undetected ($75.6\%$), compared with $285/450$ ($63.3\%$) for Uniform-Cover, a difference of $55$ passages ($12.2$ percentage points; exact two-sided McNemar $p=2.86\times 10^{-7}$). Both methods preserve nearly the same fraction of eligible context--token pairs ($42.2\%$ versus $42.1\%$), yet unpenalized \cwec{} covers $77.1\%$ of total proxy entropy before replacement versus $68.6\%$ for Uniform-Cover. Thus, the two selectors disrupt similar numbers of eligible context--token pairs, but entropy weighting concentrates edits on regions carrying more watermark evidence.

Adding the default surprisal penalty ($\lambda=0.15$) maintains nearly the same planned entropy coverage ($76.9\%$), eligible-context survival ($42.4\%$), and normalized word edit distance ($0.188$--$0.189$ across all three methods). Default \cwec{} achieves $75.1\%$ ASR@0.01, exceeding Uniform-Cover by $11.8$ percentage points ($p=1.94\times 10^{-6}$, $88$ vs.\ $35$ discordant pairs), and leads by $12.8$ percentage points on the $406$ initially detected passages ($72.4\%$ vs.\ $59.6\%$, $p=2.79\times 10^{-6}$). Prompt-clustered permutation tests on $-\log_{10} p$ favor default \cwec{} ($p = 1/20{,}001 \approx 5.0\times 10^{-5}$) against all nine external baselines in Table~\ref{tab:p0_coverage}, and \cwec{} retains higher BGE similarity than Uniform-Cover ($0.9644$ vs.\ $0.9593$). Gains over Uniform-Cover hold on every target model: Mistral-7B ($68.0\%$ vs.\ $52.7\%$), Qwen2.5-7B ($70.7\%$, or $74.7\%$ at $\lambda=0$, vs.\ $59.3\%$), and Llama-3.1-8B ($86.7\%$ vs.\ $78.0\%$).

\paragraph{Surprisal penalty and overlap updates.}
Adding the first-token surprisal penalty without entropy weighting (Uniform-Cover-Surp) lowers ASR@0.01 from $63.3\%$ to $50.9\%$ ($p=2.09\times 10^{-6}$ against Uniform-Cover; $p=1.69\times 10^{-19}$ against default \cwec{}). With uniform weights, many candidate windows share similar uncovered-token counts, so the surprisal penalty steers selection toward predictable regions: Cov.\ Tok stays virtually unchanged ($62.3\%$ vs.\ $62.4\%$), while Cov.\ $H$ falls from $68.6\%$ to $58.8\%$. With entropy-weighted coverage, the same penalty preserves the incentive to cover uncertain spans, keeping ASR@0.01 nearly unchanged ($75.6\%$ to $75.1\%$, $p=0.901$) while raising mean BGE similarity from $0.9610$ to $0.9644$. Removing coverage updates (Static-Window-Ent) clusters selections on overlapping high-entropy spans, dropping Cov.\ Tok to $34.3\%$, leaving $67.3\%$ eligible-context survival, and dropping ASR@0.01 to $38.0\%$ ($p=5.56\times 10^{-40}$ against \cwec{}). Strided-Spacing ($62.0\%$, $p=4.87\times 10^{-7}$) and LowSurp-Spaced ($47.1\%$, $p=8.54\times 10^{-24}$) also trail \cwec{}.

\paragraph{Greedy versus exact optimization.}
\cwec{}-Exact-DP computes the global optimum of the same fixed-window proxy objective $F_\lambda(S)$ over $|S|=K$. Among the $448$ passages with a positive exact objective ($> 10^{-12}$, excluding two passages with nonpositive exact objectives), the mean passage-level greedy-to-exact objective ratio is $98.18\%$ at $\lambda=0.15$ and $98.17\%$ at $\lambda=0$. Across all $450$ passages at the $20\%$ budget, greedy and exact selection reach nearly identical aggregate evasion: $75.1\%$ versus $75.3\%$ at $\lambda=0.15$ (paired McNemar $p=1.000$; interestingly, they select identical word sets on only $7/450$ passages and split $35$ vs.\ $36$ on discordant binary outcomes), and $75.6\%$ versus $77.1\%$ at $\lambda=0$ (matched unpenalized McNemar $p=0.500$; Table~\ref{tab:p0_coverage} reports $p=0.368$ because every row in Table~\ref{tab:p0_coverage} is tested against default greedy \cwec{} at $\lambda=0.15$). At the $14\%$ unpenalized budget, exact DP edges ahead ($55.3\%$ vs.\ $51.6\%$, unadjusted $p=0.036$).

Thus, two editing methods that preserve nearly the same fraction of eligible context--token pairs can differ substantially in evasion rate, consistent with proxy-entropy weighting contributing beyond unweighted window coverage.

\input{tables/roihu_p0_coverage.tex}
\FloatBarrier

\subsection{Evaluation Across Watermarking Schemes}
\label{sec:cross_wm}

Sliding-window coverage applies directly to any scheme hashing $L$-token contexts, whereas entropy weighting is motivated most directly by \textgrain{}'s calibration rule. Even without explicit entropy calibration, however, near-deterministic low-entropy steps leave little room for green-list logit shifts or Gumbel-max sampling to deviate from the modal token, motivating an evaluation of whether \cwec{}'s gains transfer to exact-binomial KGW and Aaronson Gumbel-max (Table~\ref{tab:roihu_wm}; Figure~\ref{fig:roihu_main_wm}b). On the $90$ shared unwatermarked control passages on Mistral-7B, observed false-positive counts are $0/90$ ($0.00\%$) for \textgrain{}, $2/90$ ($2.22\%$) for exact-binomial KGW, and $2/90$ ($2.22\%$) for Gumbel-max at $\alpha=0.01$, and $0/90$, $0/90$, and $1/90$ ($1.11\%$) respectively at $\alpha=0.001$, all consistent with nominal thresholds given the sample size. Because this suite uses a $90$-prompt subset of the main manifest, its Mistral-7B \textgrain{} evasion rate ($63.3\%$) differs slightly from Figure~\ref{fig:roihu_main_wm}a's $150$-prompt rate ($68.0\%$).

At the $14\%$ budget, \cwec{} lowers mean $-\log_{10} p$ and reaches higher ASR@0.01 than SIRA-2Stage on every scheme (Table~\ref{tab:roihu_wm}). At the $20\%$ budget, \cwec{} achieves higher ASR@0.01 than both TopK methods and SIRA-2Stage on every scheme: \textbf{$76.7\%$} on exact-binomial KGW (vs.\ $46.7\%$ SIRA-2Stage and $50.0\%$ \surptopk{}), \textbf{$63.3\%$} on \textgrain{} (vs.\ $35.6\%$ and $34.4\%$), and \textbf{$34.4\%$} on Gumbel-max (vs.\ $8.9\%$ and $12.2\%$; exact paired McNemar $p < 2\times 10^{-4}$ against both surprisal baselines on every scheme). Across all three schemes, \cwec{} also retains higher BGE similarity ($0.954$--$0.960$) than all selective baselines (TopK, SIRA-2Stage, and Uniform-Cover; $0.937$--$0.954$), while Random ($0.964$--$0.966$) trades much lower evasion for slightly higher embedding similarity.

Full-Paraphrase provides an unconstrained rewriting reference: it reaches $85.6\%$--$95.6\%$ ASR@0.01 with small $\Delta\log\text{PPL}$ ($+0.060$--$+0.196$), while changing most of the passage (Word Lev.\ $0.690$--$0.729$) and lowering BGE similarity ($0.9175$--$0.9214$).

Comparing \cwec{} against Uniform-Cover at the $20\%$ budget (Table~\ref{tab:roihu_wm}) yields lower continuous mean $-\log_{10} p$ for \cwec{} on all three schemes (two-sided paired permutation $p = 5.0\times 10^{-5}$ on Gumbel-max, $p = 3.0\times 10^{-4}$ on \textgrain{}, and $p = 0.0015$ on KGW) at nearly identical eligible-context survival ($42.1\%$--$43.4\%$). The corresponding ASR@0.01 gains are $13.3$ percentage points on \textgrain{} ($63.3\%$ vs.\ $50.0\%$), $8.9$ on KGW ($76.7\%$ vs.\ $67.8\%$), and $15.6$ on Gumbel-max ($34.4\%$ vs.\ $18.9\%$). After three-scheme Holm--Bonferroni correction, the binary evasion gain remains significant on Gumbel-max (raw $p=0.0094$, Holm $p=0.028$), while \textgrain{} (raw $p=0.0357$, Holm $p=0.071$) and KGW ($p=0.215$) do not clear the adjusted threshold; because continuous $-\log_{10} p$ captures evidence reductions even when passages stay on the same side of the threshold, continuous and binary tests differ in statistical power at $N=90$. On Gumbel-max, unpenalized \cwec{} ($41.1\%$) and \cwec{}-Exact-DP ($\lambda=0.15$, $44.4\%$, unadjusted $p=0.049$ vs.\ greedy \cwec{}, Holm $p=0.147$) reach higher observed evasion. Overall, \cwec{} consistently beats the per-word baselines on all three sliding-window schemes on Mistral-7B, while Gumbel-max starts farthest from the common threshold (unattacked mean $-\log_{10} p = 21.19$ vs.\ $10.14$ and $7.15$) and retains the lowest observed evasion rate at the tested budget.

\input{tables/roihu_wm_compare.tex}
\FloatBarrier

\subsection{Assumed Coverage Width and Hyperparameter Ablations}
\label{sec:ablation_perm}

To test sensitivity to the assumed coverage width $W_{\text{cover}}$, watermark strength $\beta$, and surprisal penalty $\lambda$, we pair a cross-family Mistral-7B ablation ($N=60$ passages per setting) with a same-model Qwen2.5-0.5B check ($N=20$ passages per setting) where target and proxy token boundaries coincide and replacements are deterministic.

\paragraph{Coverage width ($N=60$ per setting, $15\%$ budget).}
While the watermark hashes the preceding $L$ target tokens, \cwec{} assumes a selected word covers $W := W_{\text{cover}}$ proxy tokens (default $L+1$). Narrower widths ($W < L+1$) overlook overlap between nearby edits and permit redundant selections, whereas wider widths ($W > L+1$) credit edits for unaffected downstream tokens and skip genuinely uncovered spans. Across $W \in \{1,\dots,6\}$ ($\beta=0.36, \lambda=0$; Table~\ref{tab:roihu_ablation}), mean $-\log_{10} p$ therefore follows an approximate U-shape (and ASR@0.01 an approximate inverted-U) whose optimum shifts diagonally with $L+1$: among the six \cwec{} widths, mean $-\log_{10} p$ is minimized at $W = L+1$ for $L \in \{1,2,4\}$ ($3.44$ at $W=2$, $4.36$ at $W=3$, and $2.20$ at $W=5$), and at $W=5$ for $L=3$ ($2.39$ vs.\ $2.58$ at $W=4$, where subword splitting, infilling variability, and finite-sample variation can shift the empirical minimum by one token). At the prespecified width $W = L+1$, an aligned substitution at $L=1$ directly affects at most two positions, leaving little multi-token overlap to exploit: \cwec{} ($W=2$) and \surptopk{} both leave $20/60$ ($33.3\%$) passages undetected, while \surptopk{} attains lower mean $-\log_{10} p$ ($3.03$ vs.\ $3.44$). As context length grows ($L = 2, 3, 4$), \cwec{}'s prespecified-width evasion margin over \surptopk{} widens monotonically to $+10.0$, $+16.7$, and $+30.0$ percentage points; correspondingly, \cwec{} leaves $75.5\%$ versus $71.1\%$ eligible context--token pairs intact at $L=1$, reversing to $45.4\%$ versus $55.9\%$ at $L=4$.

\paragraph{Watermark strength and surprisal penalty.}
At fixed $L=3$ and $W=4$, Table~\ref{tab:roihu_ablation_beta} varies two parameters controlled by different parties: the generator's requested watermark strength $\beta \in \{0.20, 0.36, 0.50\}$ and the auditor's surprisal penalty $\lambda \in \{0.00, 0.15, 0.30\}$. Raising $\beta$ increases unattacked mean $-\log_{10} p$ from $7.31$ to $9.58$ and $13.32$, reducing evasion across all methods at the fixed $15\%$ budget while \cwec{} maintains a wide lead over Random, \enttopk{}, and \surptopk{}. Increasing $\lambda$ from $0.00$ to $0.30$ raises BGE similarity monotonically at every $\beta$, while its effect on evasion varies by strength: $\lambda=0.15$ serves as a practical compromise, attaining the highest observed \cwec{} evasion at $\beta=0.36$ ($46.7\%$), whereas at $\beta=0.50$ unpenalized \cwec{} reaches $30.0\%$ ASR@0.01 ($0.9700$ BGE) and $\lambda=0.15$ reaches $23.3\%$ ($0.9703$ BGE) versus $6.7\%$ ($0.9511$ BGE) for \surptopk{}. The shared setting ($L=3, W=4, \beta=0.36, \lambda=0$) was infilled separately in the two sweeps, yielding $26/60$ ($43.3\%$) evasions in Table~\ref{tab:roihu_ablation} and $25/60$ ($41.7\%$) in Table~\ref{tab:roihu_ablation_beta}, with both mean $-\log_{10} p$ values rounding to $2.58$.

\input{tables/roihu_ablation.tex}

\begin{figure}[!htbp]
\centering
\includegraphics[width=0.92\linewidth]{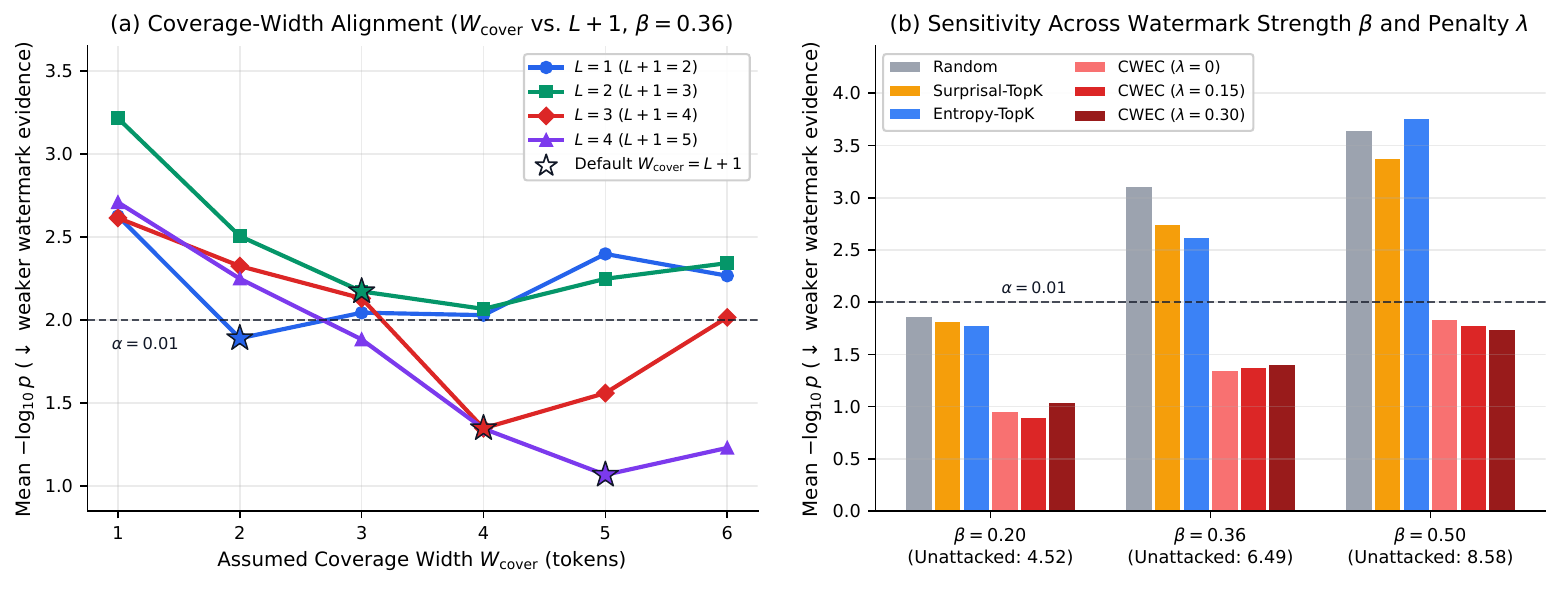}
\caption{Same-model Qwen2.5-0.5B diagnostic ($N=20$ passages per setting, $15\%$ budget; dashed lines mark individual-passage $\alpha=0.01$). \textbf{(a)}~Mean $-\log_{10} p$ ($\downarrow$) across assumed widths $W_{\text{cover}} \in \{1,\dots,6\}$ for $L \in \{1,2,3,4\}$ ($\beta=0.36, \lambda=0$; stars at $L+1$). \textbf{(b)}~Mean $-\log_{10} p$ across $\beta \in \{0.20, 0.36, 0.50\}$ ($L=3$; unattacked means below) and $\lambda \in \{0, 0.15, 0.30\}$.}
\label{fig:ablation}
\end{figure}

\paragraph{Same-model coverage-width and hyperparameter analysis.}
To test whether the coverage-width pattern persists without cross-tokenizer mismatch or neural infilling variance, we evaluate \texttt{Qwen2.5-0.5B-Instruct} as both target and proxy model on $N=20$ passages per setting ($85$--$125$ tokens, $15\%$ budget) using deterministic replacement with the highest-probability eligible alphabetic alternative among the top-$32$ next-token predictions (falling back to a deterministic lexical substitute if none qualifies; Figure~\ref{fig:ablation}). Let the passage-mean detector score be $G_n / n$ (null mean $1.000$). At $\beta=0.36$ and $\lambda=0$, $W_{\text{cover}} = L+1$ attains the lowest observed mean $-\log_{10} p$ in three of four settings (Figure~\ref{fig:ablation}a): $1.89$ ($65\%$ ASR@0.01) for $L=1$, $1.35$ ($90\%$ ASR@0.01, mean detector score $1.140$) for $L=3$, and $1.07$ ($90\%$ ASR@0.01, mean detector score $1.105$) for $L=4$. For $L=2$, $W_{\text{cover}}=3$ reaches $2.17$ ($40\%$ ASR@0.01), while $W_{\text{cover}}=4$ is slightly lower at $2.07$ ($55\%$ ASR@0.01).

At $L=3$ and $\beta=0.36$, mean $-\log_{10} p$ remains closely clustered at $1.35$, $1.38$, and $1.40$ as $\lambda$ increases from $0$ to $0.15$ and $0.30$ (Figure~\ref{fig:ablation}b), while logged mean BGE cosine similarity rises steadily ($0.9727$, $0.9769$, and $0.9821$). Across all three watermark strengths $\beta \in \{0.20, 0.36, 0.50\}$ at $L=3$, \cwec{} ($\lambda=0.15$) achieves lower mean $-\log_{10} p$ than \surptopk{} (Figure~\ref{fig:ablation}b), alongside higher logged evasion rates ($75\%$--$100\%$ versus $35\%$--$65\%$ ASR@0.01) and BGE similarity ($0.9700$--$0.9769$ versus $0.9340$--$0.9485$). In both protocols, $W_{\text{cover}} = L+1$ minimizes mean $-\log_{10} p$ among the six \cwec{} widths in three of four context lengths, with the remaining minimum at $L+2$.
\FloatBarrier
\fi

%% file: tables/roihu_main_table.tex
\ifworkshop\begin{table*}[t]\renewcommand{\arraystretch}{0.76}\scriptsize\setlength{\tabcolsep}{5.2pt}\else\begin{table}[!htbp]\small\setlength{\tabcolsep}{5.5pt}\renewcommand{\arraystretch}{1.08}\fi
\centering
\caption{\ifworkshop Multi-model evaluation on \textgrain{} ($N=450$; brackets: $95\%$ bootstrap CIs; Unattacked ASR@0.01 is the initially undetected fraction). $\uparrow$/$\downarrow$ indicate favorable directions; bold marks the best result per budget in each directional column.\else Multi-model evaluation on \textgrain{} ($N=450$ passages across three target model families; brackets show $95\%$ bootstrap CIs for mean $-\log_{10} p$, and Unattacked ASR@0.01 is the initially undetected fraction). $\uparrow$/$\downarrow$ indicate favorable metric directions; bold marks the best result at each budget in each directional column.\fi}
\label{tab:roihu_main}
\maybeResizeTable{%
\begin{tabular}{@{}lrrrrrr@{}}
\toprule
 & & \multicolumn{2}{c}{\textbf{Watermark Evasion (Primary)}} & \multicolumn{3}{c}{\textbf{Similarity \& Edit Cost}} \\
\cmidrule(lr){3-4}\cmidrule(lr){5-7}
Method & Budget & \shortstack{ASR@0.01\\$\uparrow$} & \shortstack{Mean $-\log_{10} p$ $\downarrow$\\{[95\% CI]}} & \shortstack{BGE\\Sim.\ $\uparrow$} & \shortstack{Word\\Lev.} & $\Delta\log\text{PPL}$ $\downarrow$ \\
\midrule
Unattacked & 0\% & 9.8\% & 7.53 [7.07, 8.00] & 1.0000 & 0.000 & +0.000 \\
\midrule
Random & 8\% & 20.4\% & 5.09 [4.77, 5.42] & \textbf{0.9877} & 0.077 & +0.573 \\
\enttopk{} & 8\% & 21.3\% & 4.68 [4.38, 4.99] & 0.9711 & 0.078 & +0.463 \\
\surptopk{} & 8\% & 20.9\% & 4.58 [4.29, 4.88] & 0.9662 & 0.078 & +0.425 \\
SIRA-2Stage & 8\% & 22.4\% & 4.63 [4.34, 4.94] & 0.9690 & 0.076 & \textbf{+0.420} \\
\textbf{\cwec{}} & 8\% & \textbf{27.6\%} & \textbf{3.95 [3.69, 4.21]} & 0.9818 & 0.077 & +0.534 \\
\midrule
Random & 14\% & 30.2\% & 3.81 [3.56, 4.05] & \textbf{0.9789} & 0.133 & +0.925 \\
\enttopk{} & 14\% & 34.7\% & 3.41 [3.18, 3.64] & 0.9585 & 0.134 & +0.769 \\
\surptopk{} & 14\% & 37.8\% & 3.11 [2.91, 3.33] & 0.9546 & 0.135 & +0.722 \\
SIRA-2Stage & 14\% & 38.9\% & 3.16 [2.95, 3.37] & 0.9577 & 0.132 & \textbf{+0.711} \\
\textbf{\cwec{}} & 14\% & \textbf{52.2\%} & \textbf{2.37 [2.20, 2.55]} & 0.9735 & 0.133 & +0.898 \\
\midrule
Random & 20\% & 39.3\% & 2.86 [2.68, 3.04] & \textbf{0.9702} & 0.187 & +1.238 \\
\enttopk{} & 20\% & 48.9\% & 2.50 [2.32, 2.68] & 0.9487 & 0.190 & +1.039 \\
\surptopk{} & 20\% & 52.4\% & 2.27 [2.11, 2.45] & 0.9451 & 0.191 & +0.994 \\
SIRA-2Stage & 20\% & 52.4\% & 2.28 [2.12, 2.44] & 0.9501 & 0.187 & \textbf{+0.984} \\
\textbf{\cwec{}} & 20\% & \textbf{75.1\%} & \textbf{1.47 [1.36, 1.58]} & 0.9644 & 0.189 & +1.259 \\
\bottomrule
\end{tabular}%
}
\ifworkshop\end{table*}\else\end{table}\fi

%% file: tables/roihu_p0_coverage.tex
\begin{table}[!htbp]
\centering
\footnotesize
\setlength{\tabcolsep}{1.4pt}
\renewcommand{\arraystretch}{1.08}
\caption{Coverage and solver decomposition on $450$ \textgrain{} passages at a $20\%$ word-selection budget ($406$ initially detected; Word Lev.\ $0.183$--$0.191$; dashes denote unlogged pre-replacement coverage fields). Exact two-sided McNemar $p$-values compare default greedy \cwec{} ($\lambda=0.15$, Ref.) against each row on all $450$ passages; bold marks the best result in each directional column.}
\label{tab:p0_coverage}
\begin{tabular}{@{}lrrrrrrrrrr@{}}
\toprule
 & \multicolumn{4}{c}{\textbf{Watermark Evasion (Primary)}} & \multicolumn{3}{c}{\textbf{Coverage}} & \multicolumn{3}{c}{\textbf{Similarity \& Cost}} \\
\cmidrule(lr){2-5}\cmidrule(lr){6-8}\cmidrule(lr){9-11}
Method & \shortstack{ASR@0.01 $\uparrow$\\All ($450$)} & \shortstack{ASR@0.01 $\uparrow$\\Det.\ ($406$)} & \shortstack{Mean\\$-\log_{10} p$ $\downarrow$} & \shortstack{McNemar\\$p$} & \shortstack{Cov.\\$H$ $\uparrow$} & \shortstack{Cov.\\Tok $\uparrow$} & \shortstack{Elig.\\Surv.\ $\downarrow$} & \shortstack{BGE\\Sim.\ $\uparrow$} & \shortstack{Word\\Lev.} & \shortstack{$\Delta\log$\\PPL $\downarrow$} \\
\midrule
\multicolumn{11}{@{}l}{\emph{Per-word and rewriting baselines (no window coverage)}} \\
Random & 39.3\% & 33.3\% & 2.86 & $1.0\times 10^{-37}$ & --- & --- & 54.8\% & 0.9702 & 0.187 & $+1.238$ \\
\enttopk{} & 48.9\% & 43.6\% & 2.50 & $3.1\times 10^{-23}$ & --- & --- & 55.8\% & 0.9487 & 0.190 & $+1.039$ \\
\surptopk{} & 52.4\% & 47.3\% & 2.27 & $6.7\times 10^{-18}$ & --- & --- & 52.9\% & 0.9451 & 0.191 & $+0.994$ \\
SIRA-2Stage & 52.4\% & 47.5\% & 2.28 & $2.2\times 10^{-17}$ & --- & --- & 53.4\% & 0.9501 & 0.187 & \textbf{+0.984} \\
\midrule
\multicolumn{11}{@{}l}{\emph{Window-coverage and spacing baselines (equal weights or static scores)}} \\
Static-Window-Ent & 38.0\% & 31.5\% & 3.10 & $5.6\times 10^{-40}$ & 50.4\% & 34.3\% & 67.3\% & 0.9558 & 0.183 & $+1.046$ \\
LowSurp-Spaced & 47.1\% & 41.6\% & 2.53 & $8.5\times 10^{-24}$ & 57.6\% & 61.5\% & 43.7\% & \textbf{0.9722} & 0.188 & $+1.470$ \\
Uniform-Cover-Surp & 50.9\% & 45.8\% & 2.42 & $1.7\times 10^{-19}$ & 58.8\% & 62.3\% & 42.7\% & 0.9713 & 0.189 & $+1.474$ \\
Strided-Spacing & 62.0\% & 57.9\% & 1.95 & $4.9\times 10^{-7}$ & 62.4\% & 60.7\% & 42.8\% & 0.9668 & 0.190 & $+1.289$ \\
Uniform-Cover & 63.3\% & 59.6\% & 1.85 & $1.9\times 10^{-6}$ & 68.6\% & \textbf{62.4\%} & 42.1\% & 0.9593 & 0.188 & $+1.263$ \\
\midrule
\multicolumn{11}{@{}l}{\emph{Ours: Entropy-weighted window coverage (\cwec{}; greedy Algorithm~\ref{alg:cwec} and exact 1D DP solver)}} \\
\textbf{\cwec{} ($\lambda=0$)} & 75.6\% & 72.9\% & 1.44 & $0.901$ & 77.1\% & 61.3\% & 42.2\% & 0.9610 & 0.189 & $+1.228$ \\
\textbf{\cwec{} ($\lambda=0.15$)} & 75.1\% & 72.4\% & 1.47 & Ref. & 76.9\% & --- & 42.4\% & 0.9644 & 0.189 & $+1.259$ \\
\textbf{\cwec{}-Exact-DP ($\lambda=0$)} & \textbf{77.1\%} & \textbf{74.6\%} & \textbf{1.42} & $0.368$ & \textbf{78.5\%} & 62.1\% & \textbf{41.6\%} & 0.9615 & 0.188 & $+1.206$ \\
\textbf{\cwec{}-Exact-DP ($\lambda=0.15$)} & 75.3\% & 72.9\% & 1.45 & $1.000$ & 78.3\% & 62.0\% & 41.9\% & 0.9636 & 0.188 & $+1.255$ \\
\bottomrule
\end{tabular}
\end{table}

%% file: tables/roihu_wm_compare.tex
\ifworkshop\begin{table*}[t]\renewcommand{\arraystretch}{0.83}\small\else\begin{table}[!htbp]\small\setlength{\tabcolsep}{2.4pt}\renewcommand{\arraystretch}{1.05}\fi
\centering
\caption{Cross-watermark comparison on Mistral-7B ($N=90$ passages per scheme; brackets show $95\%$ bootstrap CIs for mean $-\log_{10} p$). Selected $14\%$ rows and unconstrained Full-Paraphrase are shown for reference; bold marks the best budgeted result per scheme and budget in each directional column.}
\label{tab:roihu_wm}
\maybeResizeTable{%
\begin{tabular}{@{}llrrrrrrr@{}}
\toprule
 & & & \multicolumn{2}{c}{\textbf{Watermark Evasion (Primary)}} & \multicolumn{4}{c}{\textbf{Similarity, Survival \& Cost}} \\
\cmidrule(lr){4-5}\cmidrule(lr){6-9}
Scheme & Method & Budget & \shortstack{ASR@0.01\\$\uparrow$} & \shortstack{Mean $-\log_{10} p$ $\downarrow$\\{[95\% CI]}} & \shortstack{BGE\\Sim.\ $\uparrow$} & \shortstack{Word\\Lev.} & \shortstack{Elig.\\Surv.\ $\downarrow$} & $\Delta\log\text{PPL}$ $\downarrow$ \\
\midrule
\multirow{10}{*}{\textgrain{}} & Unattacked & 0\% & 2.2\% & 10.14 [9.11, 11.21] & 1.0000 & 0.000 & 100.0\% & +0.000 \\
\addlinespace[2pt]
 & SIRA-2Stage & 14\% & 20.0\% & 4.21 [3.71, 4.73] & 0.9524 & 0.135 & 65.2\% & \textbf{+0.676} \\
 & \cwec{} & 14\% & \textbf{35.6\%} & \textbf{3.16 [2.76, 3.59]} & \textbf{0.9729} & 0.138 & \textbf{59.4\%} & +0.906 \\
\addlinespace[2pt]
 & Random & 20\% & 25.6\% & 3.59 [3.15, 4.06] & \textbf{0.9661} & 0.197 & 55.4\% & +1.260 \\
 & \enttopk{} & 20\% & 33.3\% & 3.09 [2.71, 3.51] & 0.9438 & 0.198 & 55.4\% & +1.091 \\
 & \surptopk{} & 20\% & 34.4\% & 2.83 [2.50, 3.18] & 0.9371 & 0.197 & 53.1\% & \textbf{+0.991} \\
 & SIRA-2Stage & 20\% & 35.6\% & 2.88 [2.55, 3.24] & 0.9434 & 0.194 & 53.4\% & \textbf{+0.991} \\
 & Uniform-Cover & 20\% & 50.0\% & 2.30 [2.02, 2.60] & 0.9516 & 0.198 & \textbf{42.3\%} & +1.268 \\
 & \textbf{\cwec{}} & 20\% & \textbf{63.3\%} & \textbf{1.84 [1.60, 2.08]} & 0.9595 & 0.199 & 42.6\% & +1.265 \\
\addlinespace[2pt]
 & Full-Paraphrase & Full & 93.3\% & 0.77 [0.61, 0.94] & 0.9175 & 0.721 & 15.0\% & +0.196 \\
\midrule
\multirow{10}{*}{KGW (Binom.)} & Unattacked & 0\% & 4.4\% & 7.15 [6.55, 7.74] & 1.0000 & 0.000 & 100.0\% & +0.000 \\
\addlinespace[2pt]
 & SIRA-2Stage & 14\% & 22.2\% & 3.16 [2.84, 3.50] & 0.9538 & 0.137 & 64.2\% & \textbf{+0.650} \\
 & \cwec{} & 14\% & \textbf{46.7\%} & \textbf{2.19 [1.96, 2.42]} & \textbf{0.9674} & 0.140 & \textbf{59.3\%} & +0.829 \\
\addlinespace[2pt]
 & Random & 20\% & 35.6\% & 2.66 [2.37, 2.96] & \textbf{0.9635} & 0.201 & 54.7\% & +1.177 \\
 & \enttopk{} & 20\% & 45.6\% & 2.37 [2.09, 2.65] & 0.9463 & 0.198 & 55.2\% & +1.021 \\
 & \surptopk{} & 20\% & 50.0\% & 2.30 [2.04, 2.57] & 0.9369 & 0.198 & 51.7\% & +0.917 \\
 & SIRA-2Stage & 20\% & 46.7\% & 2.32 [2.04, 2.59] & 0.9405 & 0.195 & 52.4\% & \textbf{+0.899} \\
 & Uniform-Cover & 20\% & 67.8\% & 1.81 [1.57, 2.05] & 0.9520 & 0.200 & \textbf{42.1\%} & +1.227 \\
 & \textbf{\cwec{}} & 20\% & \textbf{76.7\%} & \textbf{1.37 [1.18, 1.56]} & 0.9542 & 0.201 & 42.7\% & +1.214 \\
\addlinespace[2pt]
 & Full-Paraphrase & Full & 95.6\% & 0.66 [0.55, 0.79] & 0.9196 & 0.729 & 14.2\% & +0.060 \\
\midrule
\multirow{10}{*}{Gumbel-max} & Unattacked & 0\% & 1.1\% & 21.19 [19.27, 23.21] & 1.0000 & 0.000 & 100.0\% & +0.000 \\
\addlinespace[2pt]
 & SIRA-2Stage & 14\% & 5.6\% & 7.83 [7.04, 8.63] & 0.9520 & 0.137 & 64.5\% & \textbf{+0.640} \\
 & \cwec{} & 14\% & \textbf{6.7\%} & \textbf{5.88 [5.22, 6.60]} & \textbf{0.9675} & 0.139 & \textbf{59.6\%} & +0.879 \\
\addlinespace[2pt]
 & Random & 20\% & 7.8\% & 7.72 [6.87, 8.58] & \textbf{0.9645} & 0.196 & 56.1\% & +1.198 \\
 & \enttopk{} & 20\% & 5.6\% & 5.81 [5.21, 6.46] & 0.9419 & 0.197 & 55.3\% & +1.036 \\
 & \surptopk{} & 20\% & 12.2\% & 4.96 [4.43, 5.51] & 0.9367 & 0.197 & 53.1\% & +0.971 \\
 & SIRA-2Stage & 20\% & 8.9\% & 5.13 [4.55, 5.71] & 0.9414 & 0.191 & 54.0\% & \textbf{+0.936} \\
 & Uniform-Cover & 20\% & 18.9\% & 3.94 [3.48, 4.44] & 0.9538 & 0.199 & \textbf{43.2\%} & +1.224 \\
 & \textbf{\cwec{}} & 20\% & \textbf{34.4\%} & \textbf{3.06 [2.67, 3.46]} & 0.9573 & 0.196 & 43.4\% & +1.264 \\
\addlinespace[2pt]
 & Full-Paraphrase & Full & 85.6\% & 1.13 [0.91, 1.38] & 0.9214 & 0.690 & 15.9\% & +0.180 \\
\bottomrule
\end{tabular}%
}
\ifworkshop\end{table*}\else\end{table}\fi

%% file: tables/roihu_ablation.tex
\begin{table}[!htbp]
\centering
\footnotesize
\setlength{\tabcolsep}{2.4pt}
\renewcommand{\arraystretch}{1.08}
\caption{Cross-family coverage-width sweep ($W := W_{\text{cover}} \in \{1,\dots,6\}$) across true context lengths $L \in \{1,2,3,4\}$ on Mistral-7B ($N=60$ passages per setting, $15\%$ budget, $\beta=0.36$, $\lambda=0$; ASR denotes ASR@0.01). Bold marks the best budgeted result in each column.}
\label{tab:roihu_ablation}
\begin{tabular}{@{}lrrrrrrrr@{}}
\toprule
 & \multicolumn{2}{c}{$L = 1$ (default $W{=}2$)} & \multicolumn{2}{c}{$L = 2$ (default $W{=}3$)} & \multicolumn{2}{c}{$L = 3$ (default $W{=}4$)} & \multicolumn{2}{c}{$L = 4$ (default $W{=}5$)} \\
\cmidrule(lr){2-3}\cmidrule(lr){4-5}\cmidrule(lr){6-7}\cmidrule(lr){8-9}
Method & ASR $\uparrow$ & \shortstack{Mean\\$-\log_{10} p$ $\downarrow$} & ASR $\uparrow$ & \shortstack{Mean\\$-\log_{10} p$ $\downarrow$} & ASR $\uparrow$ & \shortstack{Mean\\$-\log_{10} p$ $\downarrow$} & ASR $\uparrow$ & \shortstack{Mean\\$-\log_{10} p$ $\downarrow$} \\
\midrule
Unattacked (0\%) & 6.7\% & 6.62 & 0.0\% & 11.08 & 3.3\% & 9.58 & 3.3\% & 11.24 \\
\midrule
Random & 20.0\% & 4.25 & 5.0\% & 6.40 & 16.7\% & 4.30 & 6.7\% & 4.47 \\
\surptopk{} & \textbf{33.3\%} & \textbf{3.03} & 8.3\% & 5.04 & 26.7\% & 3.41 & 21.7\% & 3.74 \\
\midrule
\textbf{\cwec{}} ($W = 1$) & \textbf{33.3\%} & 3.46 & 10.0\% & 5.53 & 21.7\% & 3.93 & 21.7\% & 3.94 \\
\textbf{\cwec{}} ($W = 2$) & \textbf{33.3\%} & 3.44 & 11.7\% & 4.86 & 33.3\% & 3.44 & 28.3\% & 3.23 \\
\textbf{\cwec{}} ($W = 3$) & 25.0\% & 3.59 & \textbf{18.3\%} & \textbf{4.36} & 38.3\% & 2.91 & 35.0\% & 3.00 \\
\textbf{\cwec{}} ($W = 4$) & 26.7\% & 3.60 & 11.7\% & 4.60 & 43.3\% & 2.58 & 43.3\% & 2.34 \\
\textbf{\cwec{}} ($W = 5$) & 23.3\% & 3.78 & 13.3\% & 4.72 & \textbf{46.7\%} & \textbf{2.39} & \textbf{51.7\%} & \textbf{2.20} \\
\textbf{\cwec{}} ($W = 6$) & 26.7\% & 3.85 & 6.7\% & 5.40 & 35.0\% & 2.88 & 43.3\% & 2.71 \\
\bottomrule
\end{tabular}
\end{table}

\begin{table}[!htbp]
\centering
\footnotesize
\setlength{\tabcolsep}{2.6pt}
\renewcommand{\arraystretch}{1.08}
\caption{Cross-family sensitivity to generator strength $\beta \in \{0.20, 0.36, 0.50\}$ and \cwec{} penalty $\lambda \in \{0.00, 0.15, 0.30\}$ on Mistral-7B ($L=3$, coverage width $W=4$, $N=60$ passages per setting, $15\%$ budget; ASR denotes ASR@0.01). Bold marks the best budgeted result in each column.}
\label{tab:roihu_ablation_beta}
\begin{tabular}{@{}lrrrrrrrrr@{}}
\toprule
 & \multicolumn{3}{c}{$\beta = 0.20$} & \multicolumn{3}{c}{$\beta = 0.36$} & \multicolumn{3}{c}{$\beta = 0.50$} \\
\cmidrule(lr){2-4}\cmidrule(lr){5-7}\cmidrule(lr){8-10}
Method & ASR $\uparrow$ & \shortstack{Mean\\$-\log_{10} p$ $\downarrow$} & BGE $\uparrow$ & ASR $\uparrow$ & \shortstack{Mean\\$-\log_{10} p$ $\downarrow$} & BGE $\uparrow$ & ASR $\uparrow$ & \shortstack{Mean\\$-\log_{10} p$ $\downarrow$} & BGE $\uparrow$ \\
\midrule
Unattacked (0\%) & 5.0\% & 7.31 & 1.0000 & 3.3\% & 9.58 & 1.0000 & 0.0\% & 13.32 & 1.0000 \\
\midrule
Random & 21.7\% & 3.45 & \textbf{0.9715} & 16.7\% & 4.30 & \textbf{0.9783} & 6.7\% & 6.04 & \textbf{0.9766} \\
\enttopk{} & 25.0\% & 2.95 & 0.9497 & 23.3\% & 3.91 & 0.9501 & 5.0\% & 5.22 & 0.9518 \\
\surptopk{} & 45.0\% & 2.56 & 0.9410 & 26.7\% & 3.41 & 0.9451 & 6.7\% & 4.98 & 0.9511 \\
\midrule
\textbf{\cwec{} ($\lambda=0.00$)} & \textbf{56.7\%} & \textbf{2.03} & 0.9594 & 41.7\% & 2.58 & 0.9669 & \textbf{30.0\%} & \textbf{3.45} & 0.9700 \\
\textbf{\cwec{} ($\lambda=0.15$)} & \textbf{56.7\%} & 2.22 & 0.9642 & \textbf{46.7\%} & \textbf{2.47} & 0.9685 & 23.3\% & 3.73 & 0.9703 \\
\textbf{\cwec{} ($\lambda=0.30$)} & 51.7\% & 2.32 & 0.9659 & 41.7\% & 2.57 & 0.9707 & 20.0\% & 3.83 & 0.9726 \\
\bottomrule
\end{tabular}
\end{table}

%% file: sections/discussion_ethics.tex
\section{Implications for Watermark Design, Limitations, and Ethics}
\label{sec:discussion}

\ifworkshop
\paragraph{Design implications.}
Because a single target-token edit can alter up to $L+1$ scored positions while methods covering more estimated proxy entropy achieved higher evasion at similar survival, our findings suggest three design directions for future evaluation: (1)~shorter contexts, order-invariant \emph{MinHash}~\citep{kirchenbauer2023watermark}, or alignment-based detectors~\citep{kuditipudi2024robust}, trading edit sensitivity against deduplication and spoofing; (2)~prefix-embedding semantic hashing, requiring separate dependence and Gamma-tail calibration; and (3)~evaluating entropy-weighted detectors~\citep{li2026textgrain} or higher initial signal budgets (Figure~\ref{fig:roihu_main_wm}b; cf.~\citet{bhattacharyya2026textgrain}).

\paragraph{Limitations and Ethics.}
\cwec{} assumes $L$ is public ($W_{\text{cover}}\in\{4,5\}$ remained effective for tested $L\in\{3,4\}$), Theorem~\ref{thm:submodular} applies to $\lambda=0$, and our cross-watermark suite covers Mistral-7B ($N=90$/scheme) with a fixed benchmark key. Word edits raise causal-LM perplexity (scored by the infilling model), and meaning preservation was requested without human adjudication. While removal methods can be misused, this open-weight reference audit (no production APIs tested) informs provenance evaluation under obligations such as EU AI Act Article~50(2).
\else
Our results point to two structural factors affecting black-box resistance under bounded word replacement: the $(L+1)$-token coverage window of sliding-window hashing and the weighting of edited windows by estimated next-token entropy.

\paragraph{Architectural design directions and trade-offs.}
These findings suggest three directions for improving watermark robustness (each remains to be tested directly):
\begin{enumerate}[leftmargin=*,itemsep=1pt,topsep=1.5pt]
  \item \textbf{Shorter contexts, MinHash aggregation, or sequence alignment:} Reducing $L$ from $3$ to $1$ cuts the maximum number of directly affected positions from four to two, though shorter contexts may repeat more frequently, potentially reducing the number of eligible positions $n$ and increasing exposure to spoofing (forging a watermark without the secret key). Alternatively, under an order-invariant hashing rule such as \emph{MinHash}~\citep{kirchenbauer2023watermark}, the context is represented by the smallest token hash in the window, so an edit changes that representation only when it alters the minimum; alignment-based distortion-free detectors~\citep{kuditipudi2024robust} avoid fixed local context hashes altogether at higher detection cost.
  \item \textbf{Semantic context hashing:} Deriving context keys from prefix or preceding-sentence embeddings may preserve the context representation under synonym substitution, but requires separate analysis of dependence between detector scores and of the validity of the Gamma-tail test~\eqref{eq:gamma_tail}.
  \item \textbf{Entropy-calibrated signal distribution and detection trade-offs:} In the matched comparison between Uniform-Cover and unpenalized \cwec{} (Table~\ref{tab:p0_coverage}), higher planned proxy-entropy coverage coincided with higher evasion at nearly identical eligible-context survival, motivating study of how the distribution of watermark evidence across positions affects robustness. On Mistral-7B (Table~\ref{tab:roihu_wm}), Gumbel-max starts with much stronger unattacked detection evidence and exhibits lower observed evasion at the tested budget than \textgrain{} and KGW, whereas \textgrain{} calibrates the column-averaged distributional shift from $P_t$ via its mutual-information target; separating the effects of initial detection strength, entropy calibration, and generation fidelity requires controlled comparisons. While \citet[Section~3.2]{li2026textgrain} already examine entropy-weighted detection, evaluating its robustness against targeted edits and combining sum-tests with sparse-edit boundaries~\citep{bhattacharyya2026textgrain} remain open directions.
\end{enumerate}
Balancing false-positive control, spoofing resistance, generation fidelity, and resilience to both random perturbations and targeted contextual word substitutions remains an open design problem.

\paragraph{Limitations.}
Four limitations affect how broadly these findings generalize.

\emph{Knowledge of the context length and theory scope.} \cwec{} assumes that the context length $L$ is public, and Theorem~\ref{thm:submodular}'s $(1-1/e)$ approximation guarantee applies strictly to unpenalized coverage ($\lambda=0$). Because our threat model allows no detector queries, an auditor who does not know $L$ cannot tune it against the detector, though Table~\ref{tab:roihu_ablation} shows that widths $W_{\text{cover}} \in \{4,5\}$ both outperform \surptopk{} in evasion across the tested context lengths $L \in \{3,4\}$.

\emph{Quality of the edited passages.} Meaning preservation was requested during infilling without a formal semantic constraint or human adjudication. \cwec{} retains higher BGE cosine similarity than SIRA-2Stage, \surptopk{}, \enttopk{}, and Uniform-Cover, but embedding similarity cannot establish factual preservation. At a $20\%$ word-selection budget, \cwec{} increases mean log-perplexity by $1.259$, corresponding to roughly $3.5$ times the original geometric-mean perplexity; moreover, perplexity is evaluated under the same model that generated the replacements, which may understate fluency degradation relative to an independent language model.

\emph{Choice of proxy and infilling models.} We choose different proxy and infilling models for different targets to maintain cross-family separation. The performance of a single fixed auxiliary pair against an unidentified generator remains open.

\emph{Detector and calibration scope.} Our \textgrain{} evaluation targets the released Python reference detector with first-occurrence context deduplication, analytical Gamma-tail calibration, and one fixed benchmark secret key per scheme and context configuration (so observed control false-positive rates do not establish calibration across arbitrary keys~\citep{dao2026valid}), while the cross-watermark comparison covers Mistral-7B ($90$ prompts per scheme nested within the main prompt manifest). Evaluating longer multi-paragraph documents, human-written controls, \citet[Section~3.2]{li2026textgrain}'s context-block Monte Carlo calibration, and adaptive defenses based on MinHash or semantic context hashing all warrant future study.

\paragraph{Ethics Statement.}
Statistical watermarking is one possible technical approach to machine-readable marking obligations such as Article~50(2) of the EU AI Act~\citep{euaiact2024}. Although methods that weaken watermark detection can be misused to evade attribution, reproducible robustness audits~\citep{jovanovic2024stealing,zhang2024sand} help researchers, model providers, and policymakers assess how much editing changes a detector's decision before detector outputs are treated as evidence of AI authorship, and allow proposed defenses to be evaluated rigorously. The main benchmarks use prompts drawn from public datasets and open-weight models under the publicly documented \textgrain{} specification, while the supplementary diagnostics include purpose-written prompts. No human subjects were involved, and all evaluations ran locally on open-weight models using the publicly released reference implementation without testing or disrupting any production watermarking or detection services. Evaluation scripts and aggregated summaries are maintained to support reproducible robustness assessment.

\section{Conclusion}
\label{sec:conclusion}
We studied how the choice of edited words affects the detection of sliding-window language model watermarks under a fixed editing budget, focusing on OpenAI's released \textgrain{} reference implementation.
Under marginal-preserving sampling, token surprisal has the same key-averaged distribution as in ordinary generation; as a single random draw, however, a surprising token can still occur at a predictable position, motivating direct estimation of next-token entropy.
Because replacing one target token without shifting surrounding token boundaries can change its own lookup and up to $L$ subsequent context hashes across positions with unequal entropies, black-box resistance under a fixed budget depends strongly on which contexts an edit affects rather than simply how many eligible contexts survive.

Guided by this structure, we introduced Cascaded Window-Entropy Cover (\cwec{}), which uses a small cross-family proxy model to greedily cover high-entropy proxy windows while penalizing first-token proxy surprisal to discourage editing rare content words, and replaces selected words with an infilling model.
Across multi-model \textgrain{} benchmarks, \cwec{} substantially raises evasion over per-word entropy and surprisal selectors, and entropy weighting further improves evasion over unweighted window coverage when nearly the same fraction of eligible context--token pairs survives editing, closely approaching the exact optimum of the proxy objective.
On Mistral-7B, \cwec{} also outperforms per-word entropy and surprisal baselines and lowers continuous watermark evidence relative to unweighted coverage across \textgrain{}, KGW, and Gumbel-max, with its threshold-evasion margin over unweighted coverage strongest on Gumbel-max (where it remains statistically significant after cross-scheme correction).
At the same time, \cwec{} retains higher embedding similarity than the selective per-word and unweighted-coverage baselines while incurring a clear causal-LM perplexity cost.
Robustness evaluations should therefore include targeted word selection alongside random editing and report detection outcomes jointly with text similarity and fluency.

\ifarxiv
\paragraph{Acknowledgments.}
This work was supported by the University of Helsinki. Computational resources were provided by CSC -- IT Center for Science, Finland.
\fi
\fi

%% file: sections/appendix_proofs.tex
\appendix
\section{Complete Theoretical Proofs}
\label{app:proofs}

\subsection{Proof of Proposition~\ref{prop:surprisal} (Marginal Invariance of Token Surprisal)}
\begin{proof}
Condition on the prefix, the next-token distribution $P_t$, and the block partition at an eligible context window $c_t$. If $H(P_t) = 0$ or only one block has positive mass ($B_+ = 1$), the generator leaves $P_t$ unchanged so the claim holds trivially. Otherwise, let $\Xi$ denote the key-derived pseudorandom score table at $c_t$, and let $\tilde{P}_t(\cdot \mid \Xi)$ denote \textgrain{}'s conditional sampling law in Eq.~\eqref{eq:embed_law}.

In \textgrain{}, Sinkhorn scaling with marginal rounding~\citep{altschuler2017near} enforces exact row sums $\sum_{\ell=0}^{C-1} \pi_{b,\ell} = m_b$ for every positive-mass block ($m_b > 0$) and column sums $\sum_{b : m_b > 0} \pi_{b,\ell} = 1/C$. By exchangeability of the $C$ score columns and symmetry of the solver, $\E_{\Xi}[\pi_{b,\ell}]$ is the same for every column $\ell$, so
\begin{equation*}
  C\,\E_{\Xi}[\pi_{b,0}] = \E_{\Xi}\!\left[\sum_{\ell=0}^{C-1} \pi_{b,\ell}\right] = m_b.
\end{equation*}
For every positive-probability token $v \in \Vocab_+ := \{v \in \Vocab : P_t(v) > 0\}$, we have $m_{b(v;c_t)} > 0$, and substituting into Eq.~\eqref{eq:embed_law} yields
\begin{equation*}
  \E_{\Xi}\bigl[\tilde{P}_t(v \mid \Xi)\bigr] = \frac{P_t(v)}{m_{b(v;c_t)}} \E_{\Xi}\bigl[C \pi_{b(v;c_t), 0}\bigr] = \frac{P_t(v)}{m_{b(v;c_t)}} m_{b(v;c_t)} = P_t(v) \qquad \forall v \in \Vocab_+,
\end{equation*}
while $\tilde{P}_t(v \mid \Xi) = 0 = P_t(v)$ for any token with $P_t(v) = 0$. For any function $g : \Vocab_+ \to \R$ (on finite $\Vocab_+$, all functions are bounded and integrable),
\begin{equation*}
  \E_{\Xi, W_t \sim \tilde{P}_t(\cdot \mid \Xi)}[g(W_t)]
  = \sum_{v \in \Vocab_+} g(v)\,\E_{\Xi}[\tilde{P}_t(v \mid \Xi)]
  = \sum_{v \in \Vocab_+} g(v) P_t(v)
  = \E_{W_t \sim P_t}[g(W_t)].
\end{equation*}
Taking $g(v) = -\log P_t(v)$ establishes equality of expected token surprisal $\E[I_t] = H(P_t)$, and taking $g$ to be the indicator of any set of surprisal values establishes equality of the entire marginal distribution of $I_t$.

For Part~(2), consider two equally probable tokens assigned to distinct blocks, $P_t = (\tfrac{1}{2}, \tfrac{1}{2})$. Then $H(P_t) = H(m) = \log 2$, and for $C \ge 2$ and $\beta \in (0, 1)$, Eq.~\eqref{eq:beta_cap} gives solver target $\beta_{\text{cap}}(P_t, m) = \min(\beta, 1 - 10^{-8})$. The solver therefore has a positive mutual-information target equal to $\beta_{\text{cap}}(P_t, m)\log 2$, even though every sampled token has constant surprisal $-\log(1/2) = \log 2$. Conversely, for a binary distribution approaching concentration on one token, $P'_t = (1-\varepsilon, \varepsilon)$ with $\varepsilon \in (0, \tfrac{1}{2})$, the rare outcome has token surprisal $-\log\varepsilon \to \infty$ as $\varepsilon \to 0$, yet the next-token entropy is
\begin{equation*}
  H(P'_t) = -\varepsilon\log\varepsilon - (1-\varepsilon)\log(1-\varepsilon) = \varepsilon\log(1/\varepsilon) + \varepsilon + O(\varepsilon^2) \to 0,
\end{equation*}
which drives any entropy-calibrated mutual-information target $O(\beta H(P'_t)) \to 0$. Thus, ordering positions by token surprisal need not match their ordering by next-token entropy $H(P_t)$.
\end{proof}

\subsection{Proof of Theorem~\ref{thm:submodular} (Monotone Submodularity and \texorpdfstring{$(1-1/e)$}{(1-1/e)}-Approximation)}
\begin{proof}
Fix the proxy token ground set $\{0,\dots,T-1\}$, nonnegative weights $a_t \ge 0$ (with $\hat{H}_0 = 0$), and fixed coverage windows $C(j) = \{s_j, \dots, \min(T-1, s_j + L)\}$ for $j \in \mathcal{W}_{\text{edit}}$. Let $F(S) = \sum_{t \in \bigcup_{i \in S} C(i)} a_t$. The empty selection covers no positions, so $F(\emptyset) = 0$. For any $A \subseteq B \subseteq \mathcal{W}_{\text{edit}}$, let $U(A) = \bigcup_{i \in A} C(i)$ and $U(B) = \bigcup_{i \in B} C(i)$, so $U(A) \subseteq U(B)$. Monotonicity holds because $U(B) \setminus U(A)$ carries nonnegative weight: $F(B) - F(A) = \sum_{t \in U(B) \setminus U(A)} a_t \ge 0$.

For submodularity, let $j \in \mathcal{W}_{\text{edit}} \setminus B$. The marginal gains are
\begin{equation*}
  F(A \cup \{j\}) - F(A) = \sum_{t \in C(j) \setminus U(A)} a_t, \qquad
  F(B \cup \{j\}) - F(B) = \sum_{t \in C(j) \setminus U(B)} a_t.
\end{equation*}
Since $U(A) \subseteq U(B)$, we have $C(j) \setminus U(B) \subseteq C(j) \setminus U(A)$. Because $a_t \ge 0$ for all $t$,
\begin{equation*}
  F(A \cup \{j\}) - F(A) - \bigl(F(B \cup \{j\}) - F(B)\bigr)
  = \sum_{t \in C(j) \cap (U(B) \setminus U(A))} a_t \ge 0,
\end{equation*}
establishing submodularity.

Since $F$ is normalized, nonnegative, monotone, and submodular, the theorem of \citet{nemhauser1978analysis} guarantees that exact marginal-gain greedy maximization achieves $F(S_{\mathrm{greedy}}) \ge (1 - 1/e)\max_{|S|\le K} F(S)$ for every $1 \le K \le |\mathcal{W}_{\text{edit}}|$.
\end{proof}

\begin{remark}[Separation from target-token disruption, surprisal regularization, and exact 1D DP]
The approximation guarantee of Theorem~\ref{thm:submodular} applies to unpenalized ($\lambda=0$) weighted coverage over fixed proxy-token windows $C(j)$. For exact fixed-cardinality optimization of $F_\lambda(S)$ over $|S|=K$, sort candidates in $\mathcal{W}_{\text{edit}}$ by start index $s_j$ and define clipped right endpoints $e_j = \min(T-1, s_j+L)$, which are nondecreasing in sorted order. If candidate $i$ immediately precedes candidate $j$ in a sorted selection, selecting $j$ adds newly covered weight $\sum_{t=\max(s_j, e_i+1)}^{e_j} a_t$ (interpreted as $0$ when empty) minus the additive penalty $\lambda \hat{I}_{s_j}$; maximizing this incremental gain over preceding candidates $i$ yields an exact $O(K|\mathcal{W}_{\text{edit}}|^2)$ recurrence~\citep{cohen2019interval}. In the implementation, $\hat{H}_0 = \hat{I}_0 = 0$ because proxy token $0$ has no preceding context.

The effect of a selected word on the target detector depends on token alignment. A single aligned target-token substitution at an eligible index $r_j$ can change the token lookup at $r_j$ (within the existing keyed table for $c_{r_j}$) and alters the context window $c_t = (w_{t-L},\dots,w_{t-1})$ for up to $L$ subsequent positions $t \in \{r_j+1, \dots, \min(T_{\mathrm{tgt}}-1, r_j+L)\}$; however, subword tokenizers can share a first token across lexically distinct words, multi-token replacements can change sequence length, positions $t < L$ are unscored, and proxy-to-target transfer is empirical.

A positive surprisal penalty also changes the optimization problem. When $\lambda > 0$, subtracting $\lambda \sum_{j \in S} \hat{I}_{s_j}$ can make the penalized objective $F_\lambda(S) = F(S) - \lambda \sum_{j \in S} \hat{I}_{s_j}$ nonmonotone and negative, so \cwec{} with $\lambda > 0$ is a surprisal-regularized heuristic rather than an instance of Theorem~\ref{thm:submodular}.
\end{remark}

\subsection{Proof of Proposition~\ref{prop:gamma} (Expected Detector-Score Reduction under Fixed Eligibility)}
\begin{proof}
All expectations below condition on the alignment, edit selection $S$, target entropies $\{H(P_t)\}_{t \in \mathcal{E}}$, and eligibility information. Under the fixed aligned eligibility assumption ($\mathcal{E}' = \mathcal{E}$, $n' = n$), partition the $n = |\mathcal{E}|$ eligible target positions into covered positions $\mathcal{E}_{\text{cov}} = \mathcal{E} \cap D(S)$ and surviving positions $\mathcal{E}_{\text{surv}} = \mathcal{E} \setminus D(S)$.

Under the null-mean replacement assumption, each $t \in \mathcal{E}_{\text{cov}}$ satisfies $\E[Y'_t] = 1$, while each surviving position $t \in \mathcal{E}_{\text{surv}}$ retains $\E[Y'_t] = \E[Y_t] = 1 + \Delta_t$. Summing over $t \in \mathcal{E}$,
\begin{equation*}
  \E[G'_n] - n = \sum_{t \in \mathcal{E}_{\text{cov}}} (\E[Y'_t] - 1) + \sum_{t \in \mathcal{E}_{\text{surv}}} (\E[Y_t] - 1)
  = \sum_{t \in \mathcal{E}_{\text{surv}}} \Delta_t
  = (\E[G_n] - n) - \sum_{t \in \mathcal{E}_{\text{cov}}} \Delta_t.
\end{equation*}
Using the per-position linear entropy bounds $\underline{\kappa} H(P_t) \le \Delta_t \le \overline{\kappa} H(P_t)$ with $\underline{\kappa} > 0$ and $\sum_{t \in \mathcal{E}} H(P_t) > 0$, we have $\E[G_n] - n = \sum_{t \in \mathcal{E}} \Delta_t > 0$, as well as $\sum_{t \in \mathcal{E}_{\text{cov}}} \Delta_t \ge \underline{\kappa} \sum_{t \in \mathcal{E}_{\text{cov}}} H(P_t)$ and $\E[G_n] - n \le \overline{\kappa} \sum_{t \in \mathcal{E}} H(P_t)$. Dividing the lower bound on covered excess score by the upper bound on total excess score yields
\begin{equation*}
  \frac{\sum_{t \in \mathcal{E}_{\text{cov}}} \Delta_t}{\E[G_n] - n}
  \ge \frac{\underline{\kappa}}{\overline{\kappa}} \cdot \frac{\sum_{t \in \mathcal{E}_{\text{cov}}} H(P_t)}{\sum_{t \in \mathcal{E}} H(P_t)}
  = \frac{\underline{\kappa}}{\overline{\kappa}}\,\rho(S).
\end{equation*}
Substituting back gives $\E[G'_n] - n \le \bigl(1 - \frac{\underline{\kappa}}{\overline{\kappa}}\rho(S)\bigr)(\E[G_n] - n)$. Under equal bounds ($\underline{\kappa}=\overline{\kappa}$), this holds with equality, and dividing both sides by $\sqrt{n}$ (the standard deviation of $\GammaDist(n,1)$ under $H_0$) yields the stated contraction of the expected standardized detector $z$-score $\E[(G'_n - n)/\sqrt{n}]$.
\end{proof}

\begin{remark}[Applicability to the reference detector]
Proposition~\ref{prop:gamma} assumes fixed eligibility and per-position entropy bounds that we do not measure directly. Three additional features of the reference detector can depart from its assumptions: (1) an edited token at $r_j$ whose preceding context window $c_{r_j}$ remains unchanged uses the original keyed score table (for two distinct fixed token IDs under the idealized random partition, block collision occurs with probability $1/B$); (2) a changed context window can accidentally reproduce a watermarked context-token pair from another position, so fixed eligibility alone does not imply null-mean replacement; and (3) first-occurrence context deduplication can change the eligibility of positions outside $D(S)$ ($\mathcal{E} \to \mathcal{E}'$, $n \to n'$).
\end{remark}

\clearpage
\section{Supplementary Fixed-Slot Single-Model Diagnostic}
\label{app:impl}

While our main empirical evaluation in Section~\ref{sec:experiments} evaluates $450$ multi-model \textgrain{} passages ($406$ initially detected at $\alpha=0.01$) and $270$ cross-watermark passages without lexical fallbacks, this appendix documents a supplementary $16$-passage single-model diagnostic ($14$ initially detected) that enables lexical fallbacks solely to hold realized changed source-slot fractions identical across methods ($8.01\%$, $14.17\%$, and $19.96\%$).

\paragraph{Diagnostic setup and metric conventions.}
In this supplementary diagnostic, the adversary module loads only the proxy model (\texttt{Qwen2.5-0.5B-Instruct}~\citep{qwen25_2024}) and queries a local instruction-tuned Qwen infilling model (\texttt{qwen4:latest} via Ollama, initial sampling temperature $0.3$, retry temperature $0.5$). The evaluator module independently loads the Mistral-7B tokenizer~\citep{jiang2023mistral}, the secret key, the reference \texttt{textgrain.py} detector, and \texttt{BAAI/\allowbreak bge-base-en-v1.5}~\citep{xiao2023bge}. The adversary receives no target-model token IDs, target-model logits, or secret key material from the evaluator, and \cwec{} uses its default coverage width $W_{\text{cover}}=4$ and surprisal penalty $\lambda=0.15$. Three metrics in Tables~\ref{tab:main_n16}--\ref{tab:perm} follow diagnostic-specific definitions: (i)~\emph{Changed Slots (\%)} is the fraction of original word positions whose contents change (counting a multi-word replacement as one changed position); (ii)~\emph{4-gram Surv.} is the fraction of originally eligible (first-occurrence) context-token $4$-grams from the original passage that occur anywhere in the edited passage (regardless of post-edit eligibility); and (iii)~\emph{BGE Sim.} uses attention-mask mean pooling followed by $L_2$ normalization (whereas Section~\ref{sec:experiments} uses \texttt{[CLS]} pooling).

\paragraph{Infilling reliability and replacement failures.}
Mistral-7B~\citep{jiang2023mistral} generated $N=16$ watermarked academic and technical passages ($4$ outreach emails, $4$ paper abstracts, $4$ design notes, $2$ peer reviews, and $2$ essays; roughly $120$--$165$ tokens each) under \texttt{textgrain.py} ($L=3$, $B=32$, $C=64$, $\beta=0.36$). Before editing, across all $16$ passages, mean $-\log_{10} p$ is $7.31$ and mean detector score $G_n/n$ is $1.501$; $14/16$ passages are initially detected at $\alpha=0.01$ (with mean $-\log_{10} p = 8.19$ and mean detector score $1.548$). Across the $48$ passage--budget combinations per method ($16$ passages $\times$ $3$ budgets), when the infilling model echoed an original word after one retry or returned an invalid replacement, we selected a different word from the proxy model's $25$ most probable alternatives (using a deterministic lexical replacement if no eligible candidate remained). Fallback replacements occurred in $11$ slots for Random, $11$ for \surptopk{}, $11$ for \enttopk{}, and $17$ for \cwec{}; at least one retry was required in $13$, $14$, $23$, and $24$ passage--budget combinations ($10$, $7$, $13$, and $12$ distinct passages), respectively. In the main multi-model benchmark (Section~\ref{sec:experiments}), lexical fallbacks are removed: failed slots are retried once, left unchanged if unresolved, and logged alongside normalized word edit distance.

\begin{figure}[H]
\centering
\includegraphics[width=0.92\linewidth]{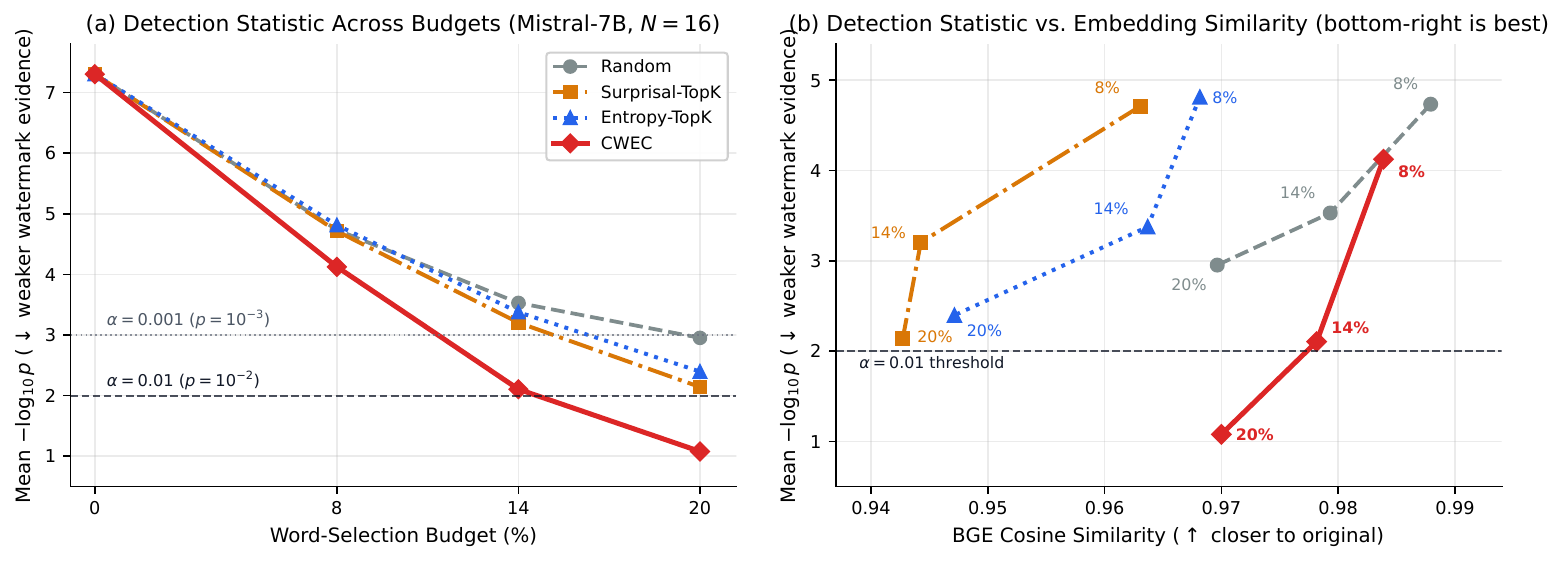}
\caption{Supplementary fixed-slot single-model diagnostic on $16$ Mistral-7B passages using \texttt{Qwen2.5-0.5B-Instruct} as the proxy model across word-selection budgets of $8\%$, $14\%$, and $20\%$. \textbf{(a)} Mean $-\log_{10} p$ ($\downarrow$) across budgets (horizontal lines mark individual-passage detection thresholds). \textbf{(b)} Mean $-\log_{10} p$ ($\downarrow$) versus BGE cosine similarity ($\uparrow$) at each budget.}
\label{fig:pareto}
\end{figure}

\paragraph{Supplementary fixed-slot results ($N=16$; initially detected $N=14$).}
Figure~\ref{fig:pareto} and Table~\ref{tab:main_n16} show that \cwec{} achieves the lowest mean and median $-\log_{10} p$, lowest mean detector score, and lowest target-model $4$-gram survival at all three budgets. At the $8\%$ budget, \cwec{}'s ASR@0.01 across all $16$ passages is $12.5\%$ (matching Unattacked and below Random's $25.0\%$). Among the $14$ initially detected passages, mean $-\log_{10} p$ falls from $8.19$ to $4.60$; the number of passages below the $\alpha=0.001$ threshold of $3.0$ rises from $1/14$ ($7.1\%$) to $3/14$ ($21.4\%$), while all $14$ remain detected at $\alpha=0.01$ (Table~\ref{tab:det14}). At the $20\%$ budget, \cwec{} reaches $87.5\%$ ASR@0.01 across all $16$ passages and $85.7\%$ ($12/14$) among the initially detected passages; its BGE cosine similarity ($0.9700$ on $N=16$, $0.9685$ on $N=14$) exceeds \surptopk{} and \enttopk{} and is close to Random ($0.9696$ on $N=16$, one-sided paired permutation $p=0.4819$ testing whether \cwec{} exceeds Random; $0.9713$ on $N=14$). Table~\ref{tab:perm} reports all $27$ unadjusted one-sided paired permutation tests ($100{,}000$ permutations each).

\begin{table}[!htbp]
\centering
\footnotesize
\setlength{\tabcolsep}{3.4pt}
\renewcommand{\arraystretch}{1.08}
\caption{Supplementary fixed-slot single-model diagnostic against the reference \textgrain{} detector ($N=16$, Mistral-7B target model, \texttt{Qwen2.5-0.5B-Instruct} proxy model). Bold marks the best result at each budget in each directional column.}
\label{tab:main_n16}
\begin{tabular}{@{}lrrrrrrrrr@{}}
\toprule
Method & Budget & \shortstack{Changed\\Slots (\%)} & \shortstack{Mean\\$-\log_{10} p$ $\downarrow$} & \shortstack{Median\\$-\log_{10} p$ $\downarrow$} & \shortstack{ASR@0.01\\$\uparrow$} & \shortstack{ASR@0.001\\$\uparrow$} & \shortstack{Det.\\Score $\downarrow$} & \shortstack{4-gram\\Surv.\ $\downarrow$} & \shortstack{BGE\\Sim.\ $\uparrow$} \\
\midrule
Unattacked & 0\% & 0.00 & 7.31 & 8.16 & 12.5\% & 18.8\% & 1.501 & 100.0\% & 1.0000 \\
\midrule
Random & 8\% & 8.01 & 4.74 & 4.92 & \textbf{25.0\%} & 25.0\% & 1.355 & 79.7\% & \textbf{0.9879} \\
\surptopk{} & 8\% & 8.01 & 4.71 & 4.64 & 12.5\% & 18.8\% & 1.359 & 77.3\% & 0.9631 \\
\enttopk{} & 8\% & 8.01 & 4.81 & 4.23 & 18.8\% & 18.8\% & 1.355 & 78.2\% & 0.9682 \\
\textbf{\cwec{}} & 8\% & 8.01 & \textbf{4.13} & \textbf{4.12} & 12.5\% & \textbf{31.2\%} & \textbf{1.331} & \textbf{74.0\%} & 0.9839 \\
\midrule
Random & 14\% & 14.17 & 3.53 & 3.38 & 12.5\% & 43.8\% & 1.292 & 66.5\% & \textbf{0.9793} \\
\surptopk{} & 14\% & 14.17 & 3.20 & 2.79 & 25.0\% & 62.5\% & 1.254 & 63.0\% & 0.9443 \\
\enttopk{} & 14\% & 14.17 & 3.38 & 2.96 & 31.2\% & 50.0\% & 1.269 & 64.9\% & 0.9637 \\
\textbf{\cwec{}} & 14\% & 14.17 & \textbf{2.10} & \textbf{2.25} & \textbf{37.5\%} & \textbf{87.5\%} & \textbf{1.193} & \textbf{56.9\%} & 0.9782 \\
\midrule
Random & 20\% & 19.96 & 2.95 & 3.03 & 25.0\% & 50.0\% & 1.248 & 56.1\% & 0.9696 \\
\surptopk{} & 20\% & 19.96 & 2.14 & 1.87 & 56.2\% & 81.2\% & 1.193 & 51.5\% & 0.9427 \\
\enttopk{} & 20\% & 19.96 & 2.40 & 1.55 & 62.5\% & 62.5\% & 1.204 & 54.5\% & 0.9471 \\
\textbf{\cwec{}} & 20\% & 19.96 & \textbf{1.08} & \textbf{0.78} & \textbf{87.5\%} & \textbf{93.8\%} & \textbf{1.093} & \textbf{40.9\%} & \textbf{0.9700} \\
\bottomrule
\end{tabular}
\end{table}

\begin{table}[!htbp]
\centering
\footnotesize
\setlength{\tabcolsep}{3.4pt}
\renewcommand{\arraystretch}{1.08}
\caption{Results on the $14$ initially detected passages (unattacked $p < 0.01$; Unattacked ASR@0.01 is $0.0\%$ by definition) of the supplementary $16$-passage diagnostic. Bold marks the best result at each budget in each directional column.}
\label{tab:det14}
\begin{tabular}{@{}lrrrrrrrrr@{}}
\toprule
Method & Budget & \shortstack{Changed\\Slots (\%)} & \shortstack{Mean\\$-\log_{10} p$ $\downarrow$} & \shortstack{Median\\$-\log_{10} p$ $\downarrow$} & \shortstack{ASR@0.01\\$\uparrow$} & \shortstack{ASR@0.001\\$\uparrow$} & \shortstack{Det.\\Score $\downarrow$} & \shortstack{4-gram\\Surv.\ $\downarrow$} & \shortstack{BGE\\Sim.\ $\uparrow$} \\
\midrule
Unattacked & 0\% & 0.00 & 8.19 & 8.35 & 0.0\% & 7.1\% & 1.548 & 100.0\% & 1.0000 \\
\midrule
Random & 8\% & 8.01 & 5.33 & 5.18 & \textbf{14.3\%} & 14.3\% & 1.398 & 78.6\% & \textbf{0.9876} \\
\surptopk{} & 8\% & 8.01 & 5.32 & 4.91 & 0.0\% & 7.1\% & 1.405 & 77.9\% & 0.9620 \\
\enttopk{} & 8\% & 8.01 & 5.45 & 4.89 & 7.1\% & 7.1\% & 1.405 & 78.0\% & 0.9659 \\
\textbf{\cwec{}} & 8\% & 8.01 & \textbf{4.60} & \textbf{4.33} & 0.0\% & \textbf{21.4\%} & \textbf{1.366} & \textbf{74.6\%} & 0.9824 \\
\midrule
Random & 14\% & 14.18 & 3.90 & 3.66 & 0.0\% & 35.7\% & 1.320 & 64.9\% & \textbf{0.9807} \\
\surptopk{} & 14\% & 14.18 & 3.64 & 2.83 & 14.3\% & 57.1\% & 1.300 & 62.6\% & 0.9450 \\
\enttopk{} & 14\% & 14.18 & 3.81 & 3.24 & 21.4\% & 42.9\% & 1.309 & 64.7\% & 0.9639 \\
\textbf{\cwec{}} & 14\% & 14.18 & \textbf{2.34} & \textbf{2.34} & \textbf{28.6\%} & \textbf{85.7\%} & \textbf{1.215} & \textbf{56.8\%} & 0.9764 \\
\midrule
Random & 20\% & 20.00 & 3.25 & 3.29 & 14.3\% & 42.9\% & 1.271 & 54.5\% & \textbf{0.9713} \\
\surptopk{} & 20\% & 20.00 & 2.38 & 1.96 & 50.0\% & 78.6\% & 1.214 & 50.8\% & 0.9430 \\
\enttopk{} & 20\% & 20.00 & 2.67 & 1.56 & 57.1\% & 57.1\% & 1.230 & 53.8\% & 0.9464 \\
\textbf{\cwec{}} & 20\% & 20.00 & \textbf{1.19} & \textbf{0.96} & \textbf{85.7\%} & \textbf{92.9\%} & \textbf{1.109} & \textbf{40.3\%} & 0.9685 \\
\bottomrule
\end{tabular}
\end{table}

\begin{table}[!htbp]
\centering
\footnotesize
\setlength{\tabcolsep}{3.8pt}
\renewcommand{\arraystretch}{1.08}
\caption{Unadjusted one-sided paired permutation tests on the supplementary $16$-passage diagnostic ($100{,}000$ permutations; $\Delta$ is unrounded \cwec{} minus comparator). \emph{Wins} counts lower \cwec{} $-\log_{10} p$; bold marks the largest favorable $\Delta$ per budget in each directional column.}
\label{tab:perm}
\begin{tabular}{@{}rlrrrrrrr@{}}
\toprule
Budget & Comparison & \shortstack{$\Delta$ Mean\\$-\log_{10} p$ $\downarrow$} & \shortstack{$p$\\($-\log_{10} p$)} & Wins & \shortstack{$\Delta$ Det.\\Score $\downarrow$} & \shortstack{$p$\\(Det.\ Score)} & \shortstack{$\Delta$ BGE\\Sim.\ $\uparrow$} & \shortstack{$p$\\(BGE)} \\
\midrule
8\%  & \cwec{} vs.\ Random      & $-0.61$ & $0.0158$   & 11/16 & $-0.023$ & $0.0777$   & $-0.0040$ & $0.7061$ \\
8\%  & \cwec{} vs.\ \surptopk{} & $-0.59$ & $0.1120$   & 11/16 & \textbf{$-$0.028} & $0.1187$   & \textbf{+0.0208} & $0.0001$ \\
8\%  & \cwec{} vs.\ \enttopk{}  & \textbf{$-$0.69} & $0.0136$   & 11/16 & $-0.024$ & $0.0996$   & $+0.0157$ & $<0.0001$ \\
\midrule
14\% & \cwec{} vs.\ Random      & \textbf{$-$1.42} & $0.0002$   & 14/16 & \textbf{$-$0.099} & $0.0002$   & $-0.0012$ & $0.6066$ \\
14\% & \cwec{} vs.\ \surptopk{} & $-1.10$ & $0.0175$   & 10/16 & $-0.061$ & $0.0385$   & \textbf{+0.0339} & $<0.0001$ \\
14\% & \cwec{} vs.\ \enttopk{}  & $-1.27$ & $0.0009$   & 14/16 & $-0.077$ & $0.0032$   & $+0.0145$ & $0.0120$ \\
\midrule
20\% & \cwec{} vs.\ Random      & \textbf{$-$1.88} & $<0.0001$  & 16/16 & \textbf{$-$0.155} & $<0.0001$  & $+0.0003$ & $0.4819$ \\
20\% & \cwec{} vs.\ \surptopk{} & $-1.06$ & $0.0007$   & 14/16 & $-0.100$ & $0.0002$   & \textbf{+0.0273} & $<0.0001$ \\
20\% & \cwec{} vs.\ \enttopk{}  & $-1.32$ & $<0.0001$  & 15/16 & $-0.110$ & $<0.0001$  & $+0.0229$ & $0.0002$ \\
\bottomrule
\end{tabular}
\end{table}
\FloatBarrier

%% file: arxiv_preprint.bbl
\begin{thebibliography}{43}
\providecommand{\natexlab}[1]{#1}
\providecommand{\url}[1]{\texttt{#1}}
\expandafter\ifx\csname urlstyle\endcsname\relax
  \providecommand{\doi}[1]{doi: #1}\else
  \providecommand{\doi}{doi: \begingroup \urlstyle{rm}\Url}\fi

\bibitem[{01NGVI-QINGYI}(2026)]{qingyi2026atw}
{01NGVI-QINGYI}.
\newblock {anti-text-watermarks}: Adversarial entropy-calibrated
  de-watermarking and provenance sanitization engine.
\newblock GitHub, version 1.0.0, 2026.
\newblock URL
  \url{https://github.com/01NGVI-QINGYI/anti-text-watermarks/tree/d63e42db387ab19afb710ff5d79f41f2bc55b9f2}.
\newblock Release dated November 2026; commit
  d63e42db387ab19afb710ff5d79f41f2bc55b9f2.

\bibitem[Aaronson(2023)]{aaronson2023watermarking}
Scott Aaronson.
\newblock Watermarking of large language models.
\newblock Simons Institute Lecture, University of California, Berkeley, 2023.

\bibitem[Allal et~al.(2025)Allal, Lozhkov, Bakouch, Bl{\'a}zquez, Penedo,
  Tunstall, Marafioti, Kydl{\'\i}{\v{c}}ek, Lajar{\'\i}n, Srivastav, Lochner,
  Fahlgren, Nguyen, Fourrier, Burtenshaw, Larcher, Zhao, Zakka, Morlon, Raffel,
  von Werra, and Wolf]{allal2025smollm2}
Loubna~Ben Allal, Anton Lozhkov, Elie Bakouch, Gabriel~Mart{\'\i}n
  Bl{\'a}zquez, Guilherme Penedo, Lewis Tunstall, Andr{\'e}s Marafioti, Hynek
  Kydl{\'\i}{\v{c}}ek, Agust{\'\i}n~Piqueres Lajar{\'\i}n, Vaibhav Srivastav,
  Joshua Lochner, Caleb Fahlgren, Xuan-Son Nguyen, Cl{\'e}mentine Fourrier, Ben
  Burtenshaw, Hugo Larcher, Haojun Zhao, Cyril Zakka, Mathieu Morlon, Colin
  Raffel, Leandro von Werra, and Thomas Wolf.
\newblock {SmolLM2}: When smol goes big --- data-centric training of a small
  language model.
\newblock \emph{arXiv preprint arXiv:2502.02737}, 2025.

\bibitem[Altschuler et~al.(2017)Altschuler, Niles-Weed, and
  Rigollet]{altschuler2017near}
Jason Altschuler, Jonathan Niles-Weed, and Philippe Rigollet.
\newblock Near-linear time approximation algorithms for optimal transport via
  {S}inkhorn iteration.
\newblock In \emph{Advances in Neural Information Processing Systems
  (NeurIPS)}, volume~30, pages 1964--1974, 2017.

\bibitem[Bhattacharyya and Bonnerjee(2026)]{bhattacharyya2026textgrain}
Swapnaneel Bhattacharyya and Soham Bonnerjee.
\newblock {textGrain} watermarking is harder to detect: can sum-tests still do
  it optimally?
\newblock \emph{arXiv preprint arXiv:2610.17655}, 2026.
\newblock URL \url{https://arxiv.org/abs/2610.17655}.

\bibitem[Cai et~al.(2026)Cai, Liu, Wang, Zhong, and Li]{cai2026understanding}
Zhongze Cai, Shang Liu, Hanzhao Wang, Huaiyang Zhong, and Xiaocheng Li.
\newblock Towards better statistical understanding of watermarking {LLMs}.
\newblock \emph{Journal of the American Statistical Association}, 121\penalty0
  (553):\penalty0 247--258, 2026.
\newblock \doi{10.1080/01621459.2026.2618290}.
\newblock URL \url{https://arxiv.org/abs/2403.13027v2}.

\bibitem[Chang et~al.(2025)Chang, Hassani, and Shokri]{chang2025smoothing}
Hongyan Chang, Hamed Hassani, and Reza Shokri.
\newblock Watermark smoothing attacks against language models.
\newblock In \emph{Findings of the Association for Computational Linguistics:
  EMNLP 2025}, pages 4915--4941, 2025.
\newblock \doi{10.18653/v1/2025.findings-emnlp.264}.
\newblock URL \url{https://aclanthology.org/2025.findings-emnlp.264/}.

\bibitem[Chauhan and Bouchard(2026)]{chauhan2026grain}
Mohit~Singh Chauhan and Dylan Bouchard.
\newblock Take it with a grain of salt: When watermarking undermines
  uncertainty quantification for {LLMs}.
\newblock \emph{arXiv preprint arXiv:2612.06243}, 2026.
\newblock URL \url{https://arxiv.org/abs/2612.06243}.

\bibitem[Cheng et~al.(2025)Cheng, Guo, Li, and Sigal]{cheng2025sira}
Yixin Cheng, Hongcheng Guo, Yangming Li, and Leonid Sigal.
\newblock Revealing weaknesses in text watermarking through self-information
  rewrite attacks.
\newblock In \emph{Proceedings of the 42nd International Conference on Machine
  Learning (ICML)}, volume 267 of \emph{Proceedings of Machine Learning
  Research}, pages 9982--10009, 2025.

\bibitem[Cohen and Gonen(2019)]{cohen2019interval}
Reuven Cohen and Mira Gonen.
\newblock On interval and circular-arc covering problems.
\newblock \emph{Annals of Operations Research}, 275\penalty0 (2):\penalty0
  281--295, 2019.
\newblock \doi{10.1007/s10479-018-3025-6}.

\bibitem[Dao et~al.(2026)Dao, Wu, Wu, and Block]{dao2026valid}
Nghi Dao, Xiaoyu Wu, Zhiwei~Steven Wu, and Adam Block.
\newblock Are {AI} watermarks valid?
\newblock \emph{arXiv preprint arXiv:2611.41706}, 2026.
\newblock URL \url{https://arxiv.org/abs/2611.41706}.

\bibitem[Dathathri et~al.(2024)Dathathri, See, Ghaisas, Huang, McAdam, Welbl,
  Bachani, Kaskasoli, Stanforth, Matejovicova, Hayes, Vyas, Merey, Brown-Cohen,
  Bunel, Balle, Cemgil, Ahmed, Stacpoole, Shumailov, Baetu, Gowal, Hassabis,
  and Kohli]{dathathri2024synthid}
Sumanth Dathathri, Abigail See, Sumedh Ghaisas, Po-Sen Huang, Rob McAdam,
  Johannes Welbl, Vandana Bachani, Alex Kaskasoli, Robert Stanforth, Tatiana
  Matejovicova, Jamie Hayes, Nidhi Vyas, Majd~Al Merey, Jonah Brown-Cohen, Rudy
  Bunel, Borja Balle, Taylan Cemgil, Zahra Ahmed, Kitty Stacpoole, Ilia
  Shumailov, Ciprian Baetu, Sven Gowal, Demis Hassabis, and Pushmeet Kohli.
\newblock Scalable watermarking for identifying large language model outputs.
\newblock \emph{Nature}, 634:\penalty0 818--823, 2024.
\newblock \doi{10.1038/s41586-024-08025-4}.

\bibitem[{European Parliament and Council}(2024)]{euaiact2024}
{European Parliament and Council}.
\newblock Regulation ({EU}) 2024/1689 of the {E}uropean {P}arliament and of the
  {C}ouncil ({A}rtificial {I}ntelligence {A}ct).
\newblock Official Journal of the European Union, OJ L, 12 July, 2024.
\newblock URL \url{http://data.europa.eu/eli/reg/2024/1689/oj}.
\newblock Article 50.

\bibitem[Fan et~al.(2019)Fan, Jernite, Perez, Grangier, Weston, and
  Auli]{fan2019eli5}
Angela Fan, Yacine Jernite, Ethan Perez, David Grangier, Jason Weston, and
  Michael Auli.
\newblock {ELI5}: Long form question answering.
\newblock In \emph{Proceedings of the 57th Annual Meeting of the Association
  for Computational Linguistics (ACL)}, pages 3558--3567, 2019.

\bibitem[Harel-Canada et~al.(2025)Harel-Canada, Erol, Choi, Liu, Song, Peng,
  and Sahai]{harelcanada2025sandcastles}
Fabrice~Y. Harel-Canada, Boran Erol, Connor Choi, Jason Liu, Gary~Jiarui Song,
  Nanyun Peng, and Amit Sahai.
\newblock Sandcastles in the storm: Revisiting the {(Im)possibility} of strong
  watermarking.
\newblock In \emph{Proceedings of the 63rd Annual Meeting of the Association
  for Computational Linguistics (Volume 1: Long Papers)}, pages 29698--29735,
  2025.
\newblock \doi{10.18653/v1/2025.acl-long.1436}.
\newblock URL \url{https://aclanthology.org/2025.acl-long.1436/}.

\bibitem[Hu et~al.(2024)Hu, Chen, Wu, Wu, Zhang, and Huang]{hu2024unbiased}
Zhengmian Hu, Lichang Chen, Xidong Wu, Yihan Wu, Hongyang Zhang, and Heng
  Huang.
\newblock Unbiased watermark for large language models.
\newblock In \emph{International Conference on Learning Representations
  (ICLR)}, 2024.

\bibitem[Huang et~al.(2026)Huang, Zhang, Zheng, Gong, Li, Liu, Liu, and
  Liang]{huang2026rlcracker}
Hanbo Huang, Yiran Zhang, Hao Zheng, Xuan Gong, Yihan Li, Lin Liu, Zhuotao Liu,
  and Shiyu Liang.
\newblock {RLCracker}: Evaluating the worst-case vulnerability of {LLM}
  watermarks with adaptive {RL} attacks.
\newblock In \emph{Proceedings of the 43rd International Conference on Machine
  Learning (ICML)}, volume 306 of \emph{Proceedings of Machine Learning
  Research}, pages 48441--48483, 2026.
\newblock URL \url{https://proceedings.mlr.press/v306/huang26ch.html}.

\bibitem[Hwang et~al.(2026)Hwang, Park, and Ok]{hwang2026inversion}
Jeongyeon Hwang, Sangdon Park, and Jungseul Ok.
\newblock {LLM} watermark evasion via bias inversion.
\newblock In \emph{Proceedings of the 43rd International Conference on Machine
  Learning (ICML)}, volume 306 of \emph{Proceedings of Machine Learning
  Research}, pages 49078--49107, 2026.
\newblock URL \url{https://proceedings.mlr.press/v306/hwang26e.html}.

\bibitem[Jiang et~al.(2023)Jiang, Sablayrolles, Mensch, Bamford, Chaplot,
  de~las Casas, Bressand, Lengyel, Lample, Saulnier, Lavaud, Lachaux, Stock,
  Le~Scao, Lavril, Wang, Lacroix, and El~Sayed]{jiang2023mistral}
Albert~Q. Jiang, Alexandre Sablayrolles, Arthur Mensch, Chris Bamford,
  Devendra~Singh Chaplot, Diego de~las Casas, Florian Bressand, Gianna Lengyel,
  Guillaume Lample, Lucile Saulnier, L{\'e}lio~Renard Lavaud, Marie-Anne
  Lachaux, Pierre Stock, Teven Le~Scao, Thibaut Lavril, Thomas Wang,
  Timoth{\'e}e Lacroix, and William El~Sayed.
\newblock Mistral 7{B}.
\newblock \emph{arXiv preprint arXiv:2310.06825}, 2023.

\bibitem[Jovanovi{\'c} et~al.(2024)Jovanovi{\'c}, Staab, and
  Vechev]{jovanovic2024stealing}
Nikola Jovanovi{\'c}, Robin Staab, and Martin Vechev.
\newblock Watermark stealing in large language models.
\newblock In \emph{Proceedings of the 41st International Conference on Machine
  Learning (ICML)}, volume 235 of \emph{Proceedings of Machine Learning
  Research}, pages 22570--22593, 2024.
\newblock URL \url{https://proceedings.mlr.press/v235/jovanovic24a.html}.

\bibitem[Kirchenbauer et~al.(2023)Kirchenbauer, Geiping, Wen, Katz, Miers, and
  Goldstein]{kirchenbauer2023watermark}
John Kirchenbauer, Jonas Geiping, Yuxin Wen, Jonathan Katz, Ian Miers, and Tom
  Goldstein.
\newblock A watermark for large language models.
\newblock In \emph{Proceedings of the 40th International Conference on Machine
  Learning (ICML)}, volume 202 of \emph{Proceedings of Machine Learning
  Research}, pages 17061--17084, 2023.

\bibitem[Krishna et~al.(2023)Krishna, Song, Karpinska, Wieting, and
  Iyyer]{krishna2023paraphrasing}
Kalpesh Krishna, Yixiao Song, Marzena Karpinska, John Wieting, and Mohit Iyyer.
\newblock Paraphrasing evades detectors of {AI}-generated text, but retrieval
  is an effective defense.
\newblock In \emph{Advances in Neural Information Processing Systems
  (NeurIPS)}, volume~36, 2023.

\bibitem[Kuditipudi et~al.(2024)Kuditipudi, Thickstun, Hashimoto, and
  Liang]{kuditipudi2024robust}
Rohith Kuditipudi, John Thickstun, Tatsunori Hashimoto, and Percy Liang.
\newblock Robust distortion-free watermarks for language models.
\newblock \emph{Transactions on Machine Learning Research (TMLR)}, 2024.

\bibitem[Li et~al.(2026{\natexlab{a}})Li, Zhang, Ren, and Gao]{li2026marksec}
Kairong Li, Zhikun Zhang, Xiao Ren, and Yunjun Gao.
\newblock {MarkSec}: Capability-aware evaluation of adversarial attacks against
  {LLM} watermarks.
\newblock \emph{arXiv preprint arXiv:2609.16681}, 2026{\natexlab{a}}.
\newblock URL \url{https://arxiv.org/abs/2609.16681}.

\bibitem[Li et~al.(2026{\natexlab{b}})Li, Wen, Chen, Long, Bai, Jain, Joly,
  Lam, Snyder-Graf, Song, Zhu, and Su]{li2026textgrain}
Xiang Li, Garrett Wen, Xiaohong Chen, Qi~Long, Jiayu Bai, Arzav Jain, Florent
  Joly, Mike Lam, Victor Snyder-Graf, Qingquan Song, Minglei Zhu, and Weijie
  Su.
\newblock {textGrain}: Entropy-calibrated watermarking for language model text.
\newblock \emph{arXiv preprint arXiv:2612.12290}, 2026{\natexlab{b}}.
\newblock URL \url{https://arxiv.org/abs/2612.12290}.

\bibitem[Liu(2026)]{liu2026budgeted}
Hongliang Liu.
\newblock Constructing budgeted {KGW} evasion through token-event evidence
  replacement.
\newblock \emph{arXiv preprint arXiv:2611.00726}, 2026.
\newblock URL \url{https://arxiv.org/abs/2611.00726}.

\bibitem[{Llama Team, AI @ Meta}(2024)]{dubey2024llama3}
{Llama Team, AI @ Meta}.
\newblock The {Llama 3} herd of models.
\newblock \emph{arXiv preprint arXiv:2407.21783}, 2024.

\bibitem[Milis et~al.(2026)Milis, Sander, Sou{\v{c}}ek, Huang, and
  Fernandez]{milis2026public}
Georgios Milis, Tom Sander, Tom{\'a}{\v{s}} Sou{\v{c}}ek, Heng Huang, and
  Pierre Fernandez.
\newblock Could {LLM} watermark detection be public?
\newblock \emph{arXiv preprint arXiv:2610.12106}, 2026.
\newblock URL \url{https://arxiv.org/abs/2610.12106}.

\bibitem[Nemhauser et~al.(1978)Nemhauser, Wolsey, and
  Fisher]{nemhauser1978analysis}
George~L. Nemhauser, Laurence~A. Wolsey, and Marshall~L. Fisher.
\newblock An analysis of approximations for maximizing submodular set
  functions---{I}.
\newblock \emph{Mathematical Programming}, 14\penalty0 (1):\penalty0 265--294,
  1978.

\bibitem[{NullMark contributors}(2026)]{nullmark2026skd}
{NullMark contributors}.
\newblock {NullMark} v0.3.0 --- sparse keyless disruption.
\newblock GitHub, Guardianec/nullmark, 2026.
\newblock URL \url{https://github.com/Guardianec/nullmark/releases/tag/v0.3.0}.

\bibitem[{OpenAI}(2026)]{openai2026reference}
{OpenAI}.
\newblock {textGrain}.
\newblock GitHub, Python reference implementation, 2026.
\newblock URL
  \url{https://github.com/openai/textgrain/tree/3894f49d0814425427524a20c833d1fb599e9974}.
\newblock Commit 3894f49d0814425427524a20c833d1fb599e9974.

\bibitem[Pang et~al.(2024)Pang, Hu, Zheng, and Smith]{pang2024nofree}
Qi~Pang, Shengyuan Hu, Wenting Zheng, and Virginia Smith.
\newblock No free lunch in {LLM} watermarking: Trade-offs in watermarking
  design choices.
\newblock In \emph{Advances in Neural Information Processing Systems
  (NeurIPS)}, volume~37, pages 138756--138788, 2024.

\bibitem[{Qwen Team}(2024)]{qwen25_2024}
{Qwen Team}.
\newblock Qwen2.5 technical report.
\newblock \emph{arXiv preprint arXiv:2412.15115}, 2024.

\bibitem[Raffel et~al.(2020)Raffel, Shazeer, Roberts, Lee, Narang, Matena,
  Zhou, Li, and Liu]{raffel2020t5}
Colin Raffel, Noam Shazeer, Adam Roberts, Katherine Lee, Sharan Narang, Michael
  Matena, Yanqi Zhou, Wei Li, and Peter~J. Liu.
\newblock Exploring the limits of transfer learning with a unified text-to-text
  transformer.
\newblock \emph{Journal of Machine Learning Research}, 21\penalty0
  (140):\penalty0 1--67, 2020.

\bibitem[Sander et~al.(2026{\natexlab{a}})Sander, Chang, Sou{\v{c}}ek, Tran,
  Lacatusu, Rebuffi, Mourachko, Parimi, Ropers, Moritz, Stark, Elsahar, and
  Fernandez]{sander2026textseal}
Tom Sander, Hongyan Chang, Tom{\'a}{\v{s}} Sou{\v{c}}ek, Tuan Tran, Valeriu
  Lacatusu, Sylvestre-Alvise Rebuffi, Alexandre Mourachko, Surya Parimi,
  Christophe Ropers, Rashel Moritz, Vanessa Stark, Hady Elsahar, and Pierre
  Fernandez.
\newblock {TextSeal}: A localized {LLM} watermark for provenance \&
  distillation protection.
\newblock \emph{arXiv preprint arXiv:2605.12456}, 2026{\natexlab{a}}.

\bibitem[Sander et~al.(2026{\natexlab{b}})Sander, Fernandez, Gat, Bao, Shi,
  Park, Lacatusu, Rebuffi, Chang, Elsahar, Sou{\v{c}}ek, Tran, Parimi, and
  Mourachko]{sander2026textseal2}
Tom Sander, Pierre Fernandez, Itai Gat, Haiming Bao, Jiaxin Shi, Jason Park,
  Valeriu Lacatusu, Sylvestre-Alvise Rebuffi, Hongyan Chang, Hady Elsahar,
  Tom{\'a}{\v{s}} Sou{\v{c}}ek, Tuan Tran, Surya Parimi, and Alexandre
  Mourachko.
\newblock {TextSeal2}: Distortion-free {LLM} watermarking with copula mixing
  and memoryless races.
\newblock \emph{arXiv preprint arXiv:2610.40613}, 2026{\natexlab{b}}.
\newblock URL \url{https://arxiv.org/abs/2610.40613}.

\bibitem[Wu and Chandrasekaran(2024)]{wu2024bypassing}
Qilong Wu and Varun Chandrasekaran.
\newblock Bypassing {LLM} watermarks with color-aware substitutions.
\newblock In \emph{Proceedings of the 62nd Annual Meeting of the Association
  for Computational Linguistics (Volume 1: Long Papers)}, pages 8549--8581,
  2024.
\newblock \doi{10.18653/v1/2024.acl-long.464}.
\newblock URL \url{https://aclanthology.org/2024.acl-long.464/}.

\bibitem[Xiao et~al.(2023)Xiao, Liu, Zhang, and Muennighoff]{xiao2023bge}
Shitao Xiao, Zheng Liu, Peitian Zhang, and Niklas Muennighoff.
\newblock {C-Pack}: Packaged resources to advance general {C}hinese embedding.
\newblock \emph{arXiv preprint arXiv:2309.07597v1}, 2023.

\bibitem[Zhang et~al.(2024)Zhang, Edelman, Francati, Venturi, Ateniese, and
  Barak]{zhang2024sand}
Hanlin Zhang, Benjamin~L. Edelman, Danilo Francati, Daniele Venturi, Giuseppe
  Ateniese, and Boaz Barak.
\newblock Watermarks in the sand: Impossibility of strong watermarking for
  language models.
\newblock In \emph{Proceedings of the 41st International Conference on Machine
  Learning (ICML)}, volume 235 of \emph{Proceedings of Machine Learning
  Research}, pages 58851--58880, 2024.
\newblock URL \url{https://proceedings.mlr.press/v235/zhang24o.html}.

\bibitem[Zhang et~al.(2026)Zhang, Zhang, Zhang, Zhang, Pan, Liu, Gill, and
  Zhang]{zhang2026character}
Zhaoxi Zhang, Xiaomei Zhang, Yanjun Zhang, He~Zhang, Shirui Pan, Bo~Liu, Asif
  Gill, and Leo~Yu Zhang.
\newblock Character-level perturbations disrupt {LLM} watermarks.
\newblock In \emph{Network and Distributed System Security Symposium (NDSS)},
  2026.
\newblock \doi{10.14722/ndss.2026.230138}.
\newblock URL
  \url{https://www.ndss-symposium.org/ndss-paper/character-level-perturbations-disrupt-llm-watermarks/}.

\bibitem[Zhao et~al.(2024)Zhao, Ananth, Li, and Wang]{zhao2024provable}
Xuandong Zhao, Prabhanjan Ananth, Lei Li, and Yu-Xiang Wang.
\newblock Provable robust watermarking for {AI}-generated text.
\newblock In \emph{The Twelfth International Conference on Learning
  Representations (ICLR)}, 2024.
\newblock URL \url{https://arxiv.org/abs/2306.17439}.

\bibitem[Zhao et~al.(2026)Zhao, Zhao, Zhang, Wei, and Li]{zhao2026markfades}
Yusheng Zhao, Jian Zhao, Tianle Zhang, Feng Wei, and Xuelong Li.
\newblock The mark fades: Adaptive evolutionary paraphrase-based attack against
  {LLM} watermarks.
\newblock In \emph{Findings of the Association for Computational Linguistics:
  ACL 2026}, pages 9428--9445, 2026.
\newblock \doi{10.18653/v1/2026.findings-acl.459}.
\newblock URL \url{https://aclanthology.org/2026.findings-acl.459/}.

\bibitem[{Zhou-Shilin}(2026)]{zhou2026synthid}
{Zhou-Shilin}.
\newblock {SynthID} text bypass.
\newblock GitHub, 2026.
\newblock URL
  \url{https://github.com/Zhou-Shilin/SynthID-Text-Bypass/tree/5e9344e199e371024dd031b95a14f504b0384e98}.
\newblock Commit 5e9344e199e371024dd031b95a14f504b0384e98, 16 August 2026.

\end{thebibliography}
